\documentclass[lettersize,journal]{IEEEtran}
\usepackage{amsmath,amsfonts}
\usepackage{algorithm}
\usepackage{array}
\usepackage[caption=false,font=normalsize,labelfont=sf,textfont=sf]{subfig}
\usepackage{textcomp}
\usepackage{stfloats}
\usepackage{url}
\usepackage{orcidlink}
\usepackage{verbatim}
\usepackage{graphicx}
\usepackage{pdfpages}
\usepackage{booktabs,multirow,graphicx,xcolor,colortbl}
\usepackage{amssymb} 
\usepackage{booktabs}
\usepackage{tabularx}
\usepackage{array}

\usepackage{cite}

\usepackage{etoolbox}
\usepackage{makecell}

\usepackage{algpseudocode}

\usepackage[table]{xcolor}

\definecolor{AblationReference}{HTML}{FFF5EB}

\makeatletter
\AtBeginDocument{%
  \ifCLASSOPTIONcompsoc
    \patchcmd{\@makecaption}
      {\hbox to\hsize{\normalfont\sffamily\footnotesize\box\@tempboxa\hfil}}
      {\hbox to\hsize{\normalfont\sffamily\footnotesize\hfil\box\@tempboxa\hfil}}
      {\typeout{IEEE caption patch: COMPSOC OK}}
      {\typeout{IEEE caption patch: COMPSOC FAILED}}%
  \else
    \patchcmd{\@makecaption}
      {\else \hbox to\hsize{\normalfont\footnotesize\box\@tempboxa\hfil}}
      {\else \hbox to\hsize{\normalfont\footnotesize\hfil\box\@tempboxa\hfil}}
      {\typeout{IEEE caption patch: JOURNAL OK}}
      {\typeout{IEEE caption patch: JOURNAL FAILED}}%
  \fi
}
\makeatother

\definecolor{myyellow}{RGB}{184, 80, 40}

\definecolor{myblue}{RGB}{46, 117, 145} 

\begin{document}

\bstctlcite{IEEEexample:BSTcontrol}

\title{Unlocking Native Fine-Grained Controllability for Token-Efficient Reasoning in LLMs and MLLMs}

\author{
Weiyang Huang,
Xuefeng Bai\orcidlink{0000-0001-7044-0683}~\IEEEmembership{Member,~IEEE},
Kehai Chen\orcidlink{0000-0002-4346-7618}~\IEEEmembership{Member,~IEEE},\\
Yibin Chen,
and Min Zhang\orcidlink{0000-0002-3895-5510}~\IEEEmembership{Member,~IEEE}
\thanks{Weiyang Huang, Xuefeng Bai, Kehai Chen, and Min Zhang are with the Institute of Computing
and Intelligence, Harbin Institute of Technology, Shenzhen, China. Yibin Chen is with Huawei Technologies, China.}%
\thanks{Corresponding author: Xuefeng Bai
(e-mail: baixuefeng@hit.edu.cn).}
}
        % <-this % stops a space

% Remember, if you use this you must call \IEEEpubidadjcol in the second
% column for its text to clear the IEEEpubid mark.

\maketitle

\begin{abstract}
Reasoning difficulty varies across tasks and evolves during problem solving, yet LLMs and MLLMs typically offer only coarse, preset modes, with finer-grained control often incurring additional post-training or supervision-construction costs.
In this work, we reveal and harness native fine-grained controllability in existing models for token-efficient reasoning.
Specifically, we find that a pre-inserted reasoning-termination boundary shapes subsequent reasoning behavior, and that selectively masking the model's attention to this boundary enables explicit, fine-grained adjustment of reasoning effort without parameter updates.
This controllability is observed in LLMs and MLLMs across multiple model scales, including both full-attention and hybrid-attention architectures.
Building on these findings, we establish an explicit reasoning-effort control interface, on which we build uncertainty-driven, step-level effort allocation at test time and structured effort-diverse rollout sampling for reinforcement learning.
Experiments across 13 model configurations and 8 benchmarks show up to 77.6\% fewer tokens than native thinking, with mean relative token reductions of 32.9\% and 35.4\% and accuracy gains of 2.3 and 0.4 percentage points in textual and multimodal reasoning, respectively.
Our rollout strategy further improves AIME24/25 accuracy by 1.7 percentage points on average over existing RL baselines while generating fewer tokens.
Our code is available at \url{https://github.com/byxw13/Native-Fine-Grained-Controllability-for-Token-Efficient}.
\end{abstract}

\begin{IEEEkeywords}
Large language models, multimodal large language models, reasoning efficiency, reinforcement learning.
\end{IEEEkeywords}

\section{Introduction}

\begin{figure}[t]
    \centering
    \includegraphics[width=\columnwidth]{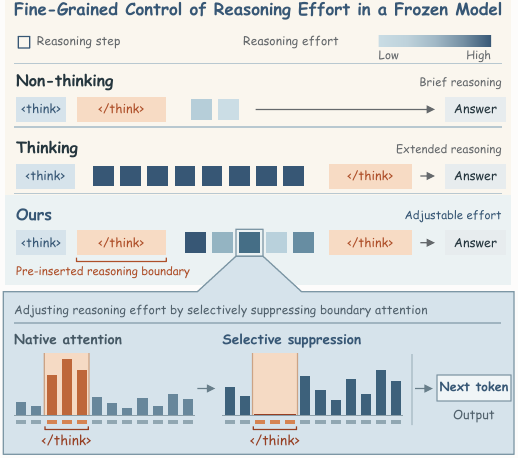}
    \caption{Fine-grained reasoning-effort control in a frozen model.
Our interface pre-inserts a reasoning boundary before generation and selectively suppresses attention to it in boundary-sensitive heads, enabling adjustable reasoning effort between native thinking and non-thinking modes.}
    \label{fig:intro_overview}
\end{figure}

Recent advances in large language models (LLMs) and multimodal large language models (MLLMs) have strengthened their capabilities through explicit chain-of-thought reasoning~\cite{deepseekr1,qwen3,qwen25vl,internvl35,cot,sc}. 
In practice, reasoning difficulty varies across tasks and across stages within a task, so effective reasoning requires adapting the degree of deliberation \cite{sat,ThinkDial}.
However, LLMs and MLLMs typically rely on coarse-grained, preset reasoning modes that offer limited flexibility to adjust deliberation throughout generation, leaving them prone to \textit{overthinking} or \textit{underthinking}~\cite{sat,cheng2025incentivizing,zhou-etal-2026-thinking,srivastava-etal-2026-llms}.
This limitation motivates {adaptive reasoning-effort control} that regulates deliberation according to task difficulty and the evolving reasoning state.

Recent studies have explored constructing training signals to improve reasoning efficiency and controllability.
L1~\cite{aggarwal2025l1} uses reinforcement learning to enforce reasoning-length constraints, while ThinkDial~\cite{ThinkDial} introduces discrete reasoning modes and Inkling~\cite{thinkingmachines2026inkling} supports continuous reasoning-effort conditioning.
Beyond explicit budget or mode conditioning, TLMRE~\cite{tlmre} employs efficiency-oriented rewards to guide compute allocation, and ATTNPO~\cite{nie2026attnpo} derives step-level supervision from internal attention signals to discourage redundant reasoning while preserving necessary steps.
However, these approaches require additional budget, efficiency, or process-supervision signals to shape reasoning behavior, incurring supervision construction and training costs that hinder rapid adaptation to new models~\cite{BudgetThinker,hu2026smartthinker,nie2026attnpo}.

Test-time methods instead regulate reasoning effort without updating model parameters, avoiding additional post-training costs.
Prompt-based methods guide generation through budget instructions, mode prefixes, or difficulty-aware step-level steering \cite{tale,midthink,sat}, while early-exit and reflection-suppression methods reduce redundant reasoning through termination decisions and lexical constraints \cite{deer,wait,cgrs}.
ASC \cite{asc} and CREST \cite{crest} further enable fine-grained regulation through internal activation interventions.
However, their steering directions are estimated from paired reasoning traces or behavior annotations, introducing additional supervision construction costs and relying on estimation accuracy for effective control.
This raises a natural question: \textbf{can fine-grained, adaptive reasoning-effort control be achieved without dedicated post-training or learning auxiliary control representations?}

In this work, we reveal {fine-grained reasoning controllability as a native capability of existing models} and harness it for explicit, adaptive control of reasoning effort, without dedicated post-training or the overhead of constructing additional supervision.
We hypothesize that models supporting both \textit{thinking} and \textit{non-thinking} may possess intermediate reasoning behaviors not explicitly exposed by their native interfaces.
We find that the model's reading of reasoning-termination signals influences the extent of subsequent deliberation.
To make this influence accessible throughout generation, as shown in Fig.~\ref{fig:intro_overview}, we deliberately pre-insert a reasoning-termination boundary into the prefix as an explicit control target.
By selectively masking boundary connections in the most responsive attention heads, we obtain relatively shallow reasoning under weak suppression and generally more extensive deliberation under stronger suppression.
More importantly, this controllability can extend to different model scales, multimodal models and hybrid attention architectures, supporting boundary influence as an effective control target across different modalities and information-propagation mechanisms.
In this way, a range of controllable reasoning effort can be exposed through targeted boundary-attention masking in the most responsive heads.

\begin{figure*}[t]
\centering
\includegraphics[width=\textwidth]{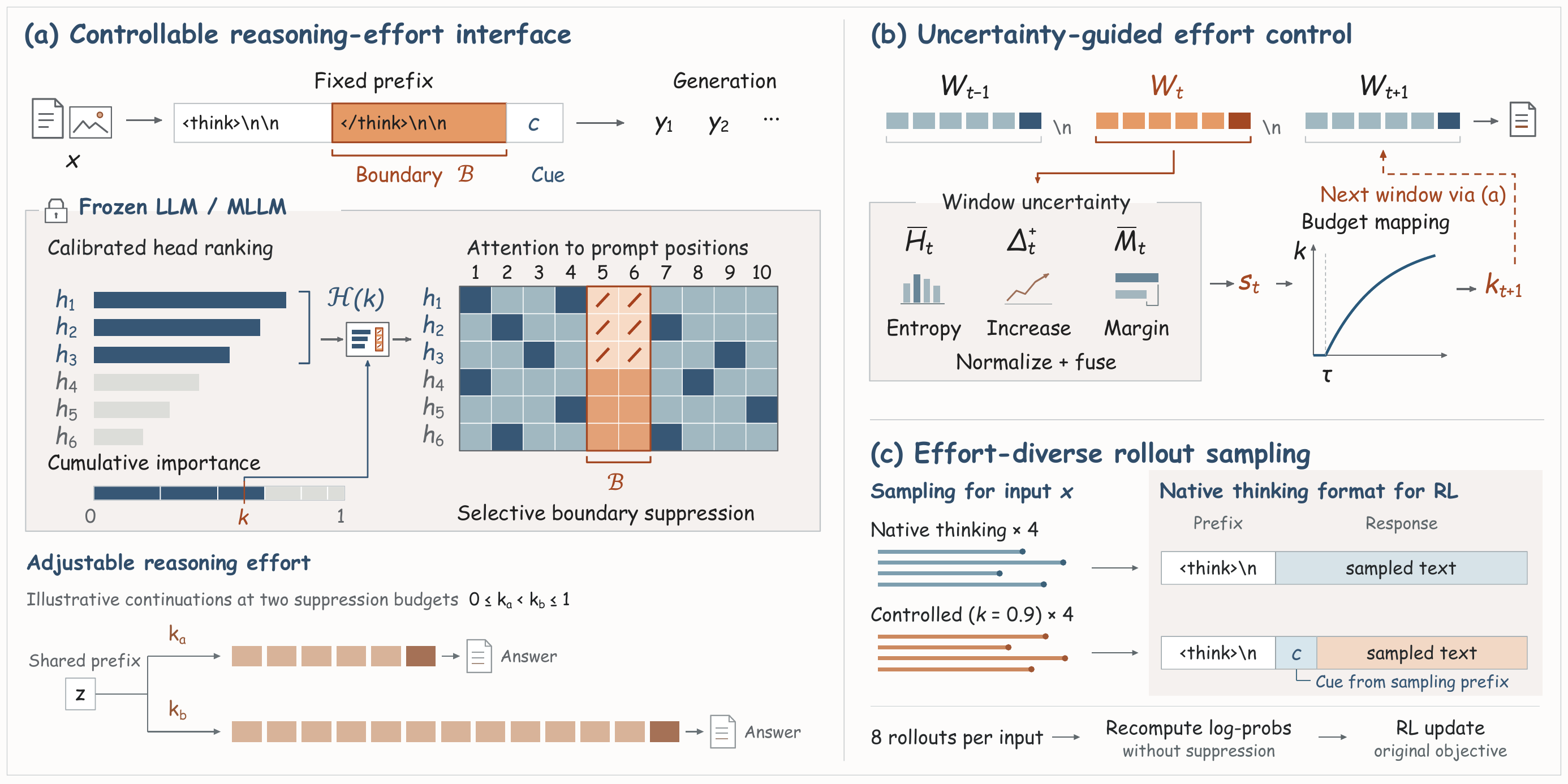}
\vspace{-0.6cm}
\caption{Overview of reasoning-effort control framework.
\textbf{(a)} Selective suppression of attention to the reasoning boundary enables fine-grained effort control.
\textbf{(b)} Generation uncertainty dynamically adjusts the suppression budget across reasoning windows.
\textbf{(c)} Native and effort-controlled rollouts are mixed for RL.}
\label{fig:method}
\end{figure*}

As illustrated in Fig.~\ref{fig:method}, building on this finding,
we first develop a {training-free interface for fine-grained reasoning-effort control}. 
The interface encapsulates the boundary intervention mechanism into an adjustable reasoning-effort interface, allowing a frozen model to access a range of reasoning efforts beyond the coarse choice between its native thinking and non-thinking modes. 
During inference, we dynamically invoke this interface according to uncertainty across different reasoning steps: encouraging more extensive deliberation when uncertainty is higher or increasing and reducing intervention when generation becomes more certain. 
Beyond inference, we incorporate it into reinforcement-learning rollout sampling, complementing stochastic decoding with controlled trajectories that introduce structured diversity in reasoning effort. 
This introduces {structured effort diversity} alongside stochastic decoding, without increasing the total number of rollouts or changing the original reward design.

We systematically evaluate our approach across \textbf{13 model configurations and 8 textual and multimodal reasoning benchmarks}, covering mathematical, scientific, code, and multimodal reasoning.
Compared with native thinking, our test-time method achieves token reductions of up to \textbf{77.6\%}, with average reductions of \textbf{32.9\% and 35.4\%} and accuracy gains of \textbf{2.3 and 0.4 percentage points} in textual and multimodal reasoning, respectively. 
In addition, our method achieves better accuracy-efficiency trade-off compared with ASC, CREST.
Latency analyses further show that these token savings translate into lower generation latency despite the intervention overhead.
When further integrated with efficient reasoning reinforcement-learning methods such as SmartThinker \cite{hu2026smartthinker} and ATTNPO \cite{nie2026attnpo}, our effort-diverse rollout sampling improves accuracy by \textbf{1.7 percentage points on average} on AIME24 and AIME25 while generating fewer tokens, without increasing training steps or rollout counts. 
These results demonstrate the effectiveness of our approach across models and modalities, as well as its applicability to both adaptive inference and reinforcement-learning sampling.

Our main contributions are summarized as follows:
\begin{itemize}
\item We reveal {fine-grained reasoning controllability as a native capability of existing models} and enable explicit adjustment of reasoning effort through selective boundary-attention intervention, without parameter updates.

\item We develop a \textbf{training-free reasoning-effort control framework} that employs selective boundary-attention suppression to explicitly adjust reasoning effort, enabling step-level effort-adaptive inference and effort-diverse rollout sampling for reinforcement learning.

\item Extensive experiments across \textbf{13 model configurations and 8 benchmarks} demonstrate up to \textbf{77.6\%} token savings with competitive accuracy in inference and further accuracy gains with fewer tokens in RL, covering textual and multimodal tasks and two attention architectures.

\end{itemize}

\section{Related Work}

\subsection{Learned Reasoning-Effort Control}

Recent studies have explored post-training reasoning models with explicit reasoning-effort control~\cite{kim-etal-2026-efficiently}, allowing a single model to adapt its reasoning effort to different computational demands. One line of work directly uses token budgets or target lengths as control signals~\cite{pmlr-v267-yu25s}. L1~\cite{aggarwal2025l1} trains models with RL to follow specified reasoning-length constraints, while BudgetThinker~\cite{BudgetThinker}, BARD~\cite{BARD}, and AnytimeReasoner~\cite{qi2025optimizing} further incorporate budget conditioning, variable-length reasoning trajectories, or budget-aware optimization to support reasoning under different computational budgets. Another line abstracts computation budgets into more intuitive reasoning modes. TOPS~\cite{Towards}, ThinkDial~\cite{ThinkDial}, SABER~\cite{SABER}, and AutoL2S~\cite{luo-etal-2026-autol2s} learn controllable reasoning behaviors at different effort levels, whereas AdaCtrl~\cite{AdaCtrl}, SelfBudgeter~\cite{SelfBudgeter}, and HBPO~\cite{Hierarchical} further incorporate difficulty-aware or adaptive budget allocation for finer-grained reasoning control.

Although these methods extend reasoning control beyond preset modes, they typically rely on post-training to establish this capability. We instead construct an adjustable interface through calibrated boundary intervention in a frozen model, harnessing its native controllability without parameter updates.

\subsection{Test-time Reasoning Control}

Test-time methods regulate reasoning effort through prompting, decoding constraints, or internal interventions~\cite{muennighoff-etal-2025-s1,li-etal-2026-steering}. 
Concise CoT~\cite{ccot} uses concise prompting, while ThinkSwitcher~\cite{liang2025thinkswitcher}, DiffAdapt~\cite{DiffAdapt}, and TALE~\cite{tale} adapt reasoning modes or token budgets according to problem difficulty. 
Early-exit methods terminate reasoning
based on confidence, answer stability, or reasoning
sufficiency~\cite{deer,tta,xiang-etal-2026-thinking}. NoWait~\cite{wait} and CGRS~\cite{cgrs} suppress reflection-related tokens; SAT~\cite{sat} dynamically switches reasoning strategies via prompting according to step-level difficulty.
Mid-Think~\cite{midthink} combines token-level reasoning and non-reasoning cues in the prompt prefix to elicit intermediate-budget reasoning.
Other test-time methods intervene directly on internal activations. ASC~\cite{asc} learns a steering direction from paired verbose and concise reasoning traces and adjusts activations along this direction to encourage shorter responses. CREST~\cite{crest} identifies behavior-related heads and derives steering vectors from labeled reasoning steps, then applies norm-preserving activation interventions at step boundaries.

Although ASC and CREST offer fine-grained control over reasoning behavior, both require supervision to estimate steering directions, and their effectiveness depends on how well these directions capture the target behaviors. 
We instead harness the native fine-grained reasoning controllability of existing models. 
By selectively suppressing attention to a pre-inserted reasoning boundary, we access this capability without constructing paired traces or behavior annotations.

\subsection{Efficient Reasoning Reinforcement Learning}

Reinforcement learning has been widely explored to improve reasoning efficiency~\cite{aggarwal2025l1,cheng2025incentivizing,xiong-etal-2026-etr,liu-etal-2026-tokens}. DAST~\cite{dast} introduces difficulty-aware token budgets and budget-aware preference optimization to reduce redundant reasoning, while L2T~\cite{l2t} derives dense process rewards from information gain to promote effective reasoning with fewer tokens. More recently, SmartThinker~\cite{hu2026smartthinker} dynamically calibrates CoT length and adjusts length rewards, whereas ATTNPO~\cite{nie2026attnpo} leverages attention signals for step-level credit assignment to distinguish necessary from redundant reasoning.

These approaches shape reasoning behavior through efficiency-oriented training signals. 
Our method complements these objectives through controlled rollout construction: we mix native-thinking and effort-controlled trajectories to introduce structured effort diversity alongside stochastic decoding, while keeping the rollout count and reward criteria unchanged.

\section{Intrinsic Controllability of Reasoning effort}
\label{sec:intrinsic_controllability}
We begin by investigating whether reasoning effort can be controlled through an explicitly introduced reasoning-termination boundary in frozen models.
Motivated by the distinction between native thinking and non-thinking modes, we deliberately pre-insert this boundary into the generation prefix to establish a fixed control target.
We then investigate how the model attends to this boundary and show that selectively suppressing its influence enables fine-grained intermediate reasoning effort beyond the native modes (Secs.~\ref{sec:effort_interface} and~\ref{sec:effort_analysis}).
This control interface further extends across textual and multimodal models with different architectures (Sec.~\ref{sec:control_generalization}).

\subsection{Reasoning Boundaries as Internal Control Sites}
\label{sec:effort_interface}
\label{sec:boundary_control_implementation}

We first examine whether attention to the pre-inserted reasoning boundary affects reasoning continuation and whether this effect is concentrated in particular attention heads.

Table~\ref{tab:generation_prefixes} summarizes the generation prefixes considered in this work.
Given an input question $x$, the thinking mode appends
\texttt{<think>\textbackslash n} through the tokenizer's generation template, leaving the reasoning segment open.
In contrast, the non-thinking mode additionally pre-inserts the termination span
\texttt{</think>\textbackslash n\textbackslash n}, closing the reasoning segment.

\begin{table}[t]
\centering
\caption{Generation prefixes used by different reasoning modes.
\texttt{\textbackslash n} denotes a newline, and $c$ is a model-specific continuation cue.}
\label{tab:generation_prefixes}
\small
\setlength{\tabcolsep}{4pt}
\begin{tabular}{@{}ll@{}}
\toprule
Mode & Prefix appended after question $x$ \\
\midrule
Native thinking
& \texttt{<think>\textbackslash n} \\
Native non-thinking
& \texttt{<think>\textbackslash n\textbackslash n</think>\textbackslash n\textbackslash n} \\
Ours
& \texttt{<think>\textbackslash n\textbackslash n</think>\textbackslash n\textbackslash n}\,$c$ \\
\bottomrule
\end{tabular}
\end{table}

\begin{figure*}[t]
    \centering
    \includegraphics[width=\textwidth]{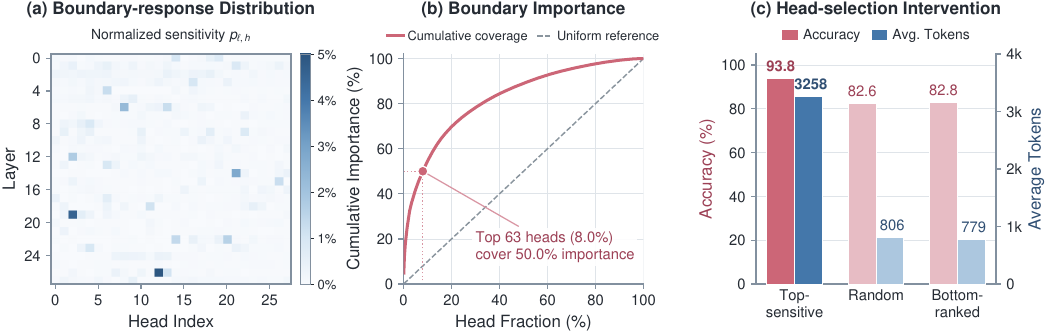}
    \caption{Analysis of boundary-sensitive attention heads on DeepSeek-R1-Distill-Qwen-7B over MATH500.
    \textbf{(a)} Distribution of normalized boundary sensitivity across layers and attention heads.
    \textbf{(b)} Cumulative boundary importance after ranking heads by sensitivity; the top 63 heads (8.0\% of all heads) capture 50.0\% of the total importance.
    \textbf{(c)} Intervention results when suppressing attention to the boundary in same number of top-sensitive, random, or bottom-ranked heads.}
    \label{fig:boundary_head_analysis}
\end{figure*}

\begin{figure*}[t]
    \centering
    \includegraphics[width=\textwidth]{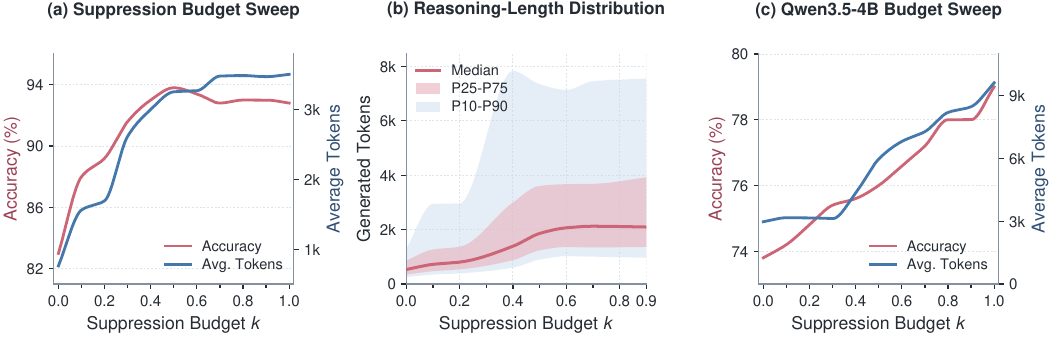}
    \caption{Reasoning-effort control across modalities and architectures.
    \textbf{(a)} Accuracy and average generation length of DeepSeek-R1-Distill-Qwen-7B on MATH500 under different suppression budgets $k$.
    \textbf{(b)} Corresponding generation-length distributions, showing the median together with the 25--75th and 10--90th percentile ranges.
    \textbf{(c)} Accuracy and average generation length of Qwen3.5-4B on a 100-example subset of the MMMU validation set under different suppression budgets.
    Each budget is held fixed throughout generation.}
    \label{fig:reasoning_effort_analysis}
\end{figure*}

Motivated by the structural difference between native thinking and non-thinking modes, we deliberately construct a generation prefix containing a pre-inserted reasoning-termination boundary.
Specifically, we adopt the native non-thinking prefix and explicitly place the termination span before decoding, using it as a fixed control target rather than a model-generated stopping signal.
We then append a model-specific continuation cue $c$ to encourage the model to resume reasoning beyond this boundary.
We use the first token typically generated under native thinking mode, e.g.,
\texttt{Alright} for DS-Qwen and \texttt{Okay} for Qwen3.\footnote{
The continuation cue is model-specific.
See the ``Continuation Cue Selection'' analysis in
Sec.~\ref{sec:ablation} and Fig.~\ref{fig:interface_ablation}(c) for details.}
This cue encourages the model to resume reasoning, but by itself does not provide stable fine-grained control over reasoning effort.
The pre-inserted termination span is the key structural signal distinguishing native thinking from non-thinking mode.
Our boundary ablations support treating the complete tokenized span
\texttt{</think>\textbackslash n\textbackslash n}, rather than
\texttt{</think>} alone, as the effective reasoning boundary.\footnote{
See Sec.~\ref{sec:ablation} and Fig.~\ref{fig:interface_ablation}(b).
We hypothesize that the closing marker and the subsequent newline tokens jointly encode the reasoning-termination transition.}
As illustrated in Fig.~\ref{fig:method}(a), we examine the model's reliance on this boundary by intervening on attention to its positions:
\begin{equation}
\mathcal{B}
= \operatorname{Pos}\!\left(
\operatorname{Tok}\!\left(
\text{\texttt{</think>\textbackslash n\textbackslash n}}
\right)\right),
\label{eq:reasoning_boundary}
\end{equation}
where $\operatorname{Tok}(\cdot)$ denotes the model's tokenizer and
$\operatorname{Pos}(\cdot)$ returns the corresponding positions in the input sequence. Our intervention targets only these fixed prefix positions,
rather than termination markers subsequently generated
by the model.

We use lightweight calibration to identify attention heads that respond strongly to the reasoning boundary.
Specifically, we randomly sample 100 questions from the MATH training set, excluding any overlap with MATH500.
Calibration uses the native non-thinking prefix without boundary-attention suppression and only collects attention statistics.
The same calibration set is reused across all benchmarks.

For calibration example $n$ at decoding step $t$, let
$A_{\ell,h,t,j}^{(n)}$ denote the attention weight from the current generation position to position $j$ in head $h$ of layer $\ell$.
We define its attention mass on the reasoning boundary $\mathcal{B}_n$ as
\begin{equation}
r_{\ell,h}^{(n,t)}
=
\sum_{j\in\mathcal{B}_n}
A_{\ell,h,t,j}^{(n)}.
\label{eq:boundary_attention_mass}
\end{equation}

Averaging over decoding steps and then across calibration examples yields the boundary-response score of each head:
\begin{equation}
s_{\ell,h}
=
\frac{1}{N}
\sum_{n=1}^{N}
\frac{1}{T_n}
\sum_{t=1}^{T_n}
r_{\ell,h}^{(n,t)},
\label{eq:head_boundary_score}
\end{equation}
where $N=100$ and $T_n$ denotes the generation length of example $n$.
A larger $s_{\ell,h}$ indicates a stronger response to the reasoning boundary.
We further normalize scores across heads:
\begin{equation}
p_{\ell,h}
=
\frac{s_{\ell,h}}
{\sum_{\ell',h'} s_{\ell',h'}}.
\label{eq:normalized_head_importance}
\end{equation}
$p_{\ell,h}$ represents the relative boundary importance of head $(\ell,h)$.

We visualize these calibrated scores across all layers and attention heads of DeepSeek-R1-Distill-Qwen-7B.
Figure~\ref{fig:boundary_head_analysis}(a) shows that boundary sensitivity is highly non-uniform across attention heads, with strong responses concentrated in a small subset.
These sensitive heads are not confined to a particular depth of the network: the top 63 heads are broadly distributed across early, middle, and late layers, indicating that the sparsity is primarily head-wise rather than layer-wise.
Figure~\ref{fig:boundary_head_analysis}(b) further quantifies this concentration: the top 63 heads constitute only 8.0\% of all heads but account for 50.0\% of the total normalized boundary importance.
These results identify a sparse yet cross-layer subset of heads with strong boundary responses, motivating a targeted intervention to test their functional relevance.
To test whether boundary-sensitive heads influence reasoning continuation, we selectively suppress their attention to the reasoning boundary.
For a selected head set $\mathcal{H}$, we mask the pre-softmax attention logits associated with boundary positions during decoding.
Let $L_{\ell,h,t,j}$ denote the attention logit from the current generation position to position $j$.
For each $(\ell,h)\in\mathcal{H}$, we define
\begin{equation}
\widetilde{L}_{\ell,h,t,j}
=
\begin{cases}
-\infty, & j\in\mathcal{B}, \\[3pt]
L_{\ell,h,t,j}, & j\notin\mathcal{B},
\end{cases}
\label{eq:boundary_logit_suppression}
\end{equation}
and obtain the modified attention distribution as
\begin{equation}
\widetilde{A}_{\ell,h,t,:}
=
\operatorname{softmax}
\left(
\widetilde{L}_{\ell,h,t,:}
\right).
\label{eq:suppressed_attention}
\end{equation}
As illustrated in Fig.~\ref{fig:method}(a), this operation prevents the selected heads from attending to the pre-inserted reasoning boundary while renormalizing their attention over the remaining context.
Unselected heads retain their original attention computation.

We compare equally sized sets of top-sensitive, random, and bottom-ranked heads, applying the same boundary-attention intervention to each set.
As shown in Fig.~\ref{fig:boundary_head_analysis}(c), all three sets contain 63 heads.
Suppressing boundary attention in the top-sensitive heads yields 3,258 average tokens and 93.8\% accuracy, whereas random and bottom-ranked selections produce only 806 and 779 tokens, with accuracies of 82.6\% and 82.8\%, respectively.
Thus, the pronounced change in reasoning behavior cannot be explained by applying the intervention to an arbitrary set of attention heads.
Instead, it is specifically associated with the heads identified as sensitive to the reasoning boundary.
Together, these results support boundary attention as an internal control site for reasoning continuation and establish calibrated head selection as an effective way to access it.

\subsection{Fine-Grained Control of Reasoning effort}
\label{sec:effort_analysis}

Having identified boundary-sensitive heads and verified their functional relevance, we next examine whether varying the extent of intervention yields intermediate reasoning effort.
Figure~\ref{fig:method}(a) illustrates the resulting interface: a calibrated head ranking maps an intervention budget to a selected head set, allowing the model's reliance on the reasoning boundary to be adjusted.
We rank all $M$ attention heads in descending order of their boundary-response scores:
\begin{equation}
s_{\pi_1}
\ge
s_{\pi_2}
\ge
\cdots
\ge
s_{\pi_M},
\label{eq:head_ranking}
\end{equation}
where $\pi_i$ denotes the $i$-th ranked head.

Based on this ranking, we introduce a boundary-importance coverage budget
$k\in[0,1]$ to determine which heads are intervened on.
For $k=0$, no head is selected, i.e.,
$\mathcal{H}(0)=\varnothing$.
For $k>0$, we select the shortest ranked prefix whose cumulative normalized importance reaches $k$:
\begin{equation}
m(k)
=
\min
\left\{
m:
\sum_{i=1}^{m} p_{\pi_i}
\ge
k
\right\}.
\label{eq:selected_head_count}
\end{equation}

The corresponding selected head set is
\begin{equation}
\mathcal{H}(k)
=
\{\pi_1,\pi_2,\ldots,\pi_{m(k)}\}.
\label{eq:head_selection}
\end{equation}
Thus, $k$ controls the cumulative boundary importance covered by the intervention rather than the fraction of selected heads.
For each selected head, we apply the boundary-attention suppression defined in
Eqs.~\eqref{eq:boundary_logit_suppression} and~\eqref{eq:suppressed_attention}.
Increasing $k$ progressively expands the calibrated boundary importance under intervention.
We evaluate this control variable under the DS-Qwen-7B/MATH500, keeping $k$ fixed throughout each generation.

Figure~\ref{fig:reasoning_effort_analysis}(a) shows that increasing the suppression budget $k$ systematically increases generation length, from 761 tokens at $k=0$ to 3.5K tokens at larger budgets.
Accuracy initially improves with deeper reasoning, but saturates and slightly declines beyond an intermediate budget.
This behavior demonstrates that $k$ provides effective fine-grained control over reasoning effort, while also showing that uniformly deeper reasoning is not always beneficial.
Figure~\ref{fig:reasoning_effort_analysis}(b) further examines the distribution of generation lengths rather than their averages alone.
As $k$ increases, both the median and the central quantile ranges shift toward longer generations, indicating that the increase in average tokens reflects a systematic change in reasoning behavior rather than being driven solely by a few long-tail responses.
The widening upper quantiles further indicate greater variation in generated reasoning lengths across individual problems.
These results establish a parameterized reasoning-effort interface within the frozen model: adjusting the boundary-importance coverage yields graded intermediate reasoning behavior without updating model parameters.

\subsection{Generalization across Modalities and Architectures}
\label{sec:control_generalization}

We next examine whether the reasoning-effort controllability identified above generalizes across models, modalities, and architectures.
To this end, we extend boundary intervention to Qwen3.5, a multimodal model that combines full attention with Gated DeltaNet linear attention.
The two types of heads are calibrated and ranked separately, with the same cumulative-importance budget $k$ applied to each type according to the selection rule described above.
For Qwen3.5, the intervention window comprises the closing token and its immediately preceding and following tokens.
Full-attention layers follow the boundary-attention suppression mechanism described above.

In linear-attention layers, historical information is compressed into a recurrent state rather than represented by explicit softmax attention weights.
Within a given layer, let $\mathbf{S}_{h,t}$ denote the recurrent state of head $h$ at step $t$, and let $\mathbf{q}_{h,t}$ denote its query vector.
The recurrent output is
\begin{equation}
\mathbf{o}_{h,t}
=
\mathbf{q}_{h,t}^{\top}\mathbf{S}_{h,t}.
\label{eq:linear_recurrent_readout}
\end{equation}
We maintain an auxiliary low-rank state $\mathbf{B}_{h,t}$ that records the contributions written at the boundary positions and propagates them through subsequent decay and delta updates.
Let $\delta_h(k)\in\{0,1\}$ indicate whether head $h$ is selected under budget $k$.
Subtracting the tracked boundary contribution yields the corrected recurrent output:
\begin{equation}
\widetilde{\mathbf{o}}_{h,t}
=
\mathbf{o}_{h,t}
-
\delta_h(k)\,
\mathbf{q}_{h,t}^{\top}\mathbf{B}_{h,t}.
\label{eq:linear_boundary_correction}
\end{equation}
Thus, only selected heads have their tracked boundary contributions subtracted, while unselected heads retain their original recurrent outputs.
The budget $k$ determines the extent of boundary-contribution suppression through the selected head set.
Linear-attention layers also contain a width-4 causal convolution before the recurrent update, through which boundary information can propagate to up to three subsequent positions.
We therefore perform selective causal-convolution replacement once during prefill.
Let $\mathbf{c}_t$ denote the original convolution output at an affected post-boundary position, and let $\mathbf{c}_t^{-\mathcal{B}}$ denote the corresponding output recomputed with the intervention window $\mathcal{B}$ omitted from the convolution input stream.
Using a binary channel mask $\mathbf{m}(k_{\mathrm{pre}})$ determined by the prefill budget $k_{\mathrm{pre}}$, we apply
\begin{equation}
\widetilde{\mathbf{c}}_t
=
\mathbf{c}_t
+
\mathbf{m}(k_{\mathrm{pre}})
\odot
\bigl(
\mathbf{c}_t^{-\mathcal{B}}-\mathbf{c}_t
\bigr),
\label{eq:selective_conv_replacement}
\end{equation}
where $\odot$ denotes elementwise multiplication.
The mask includes the private value channels of selected heads; shared query/key channels are included only when all value heads sharing them are selected.
Corresponding convolution-cache entries are updated under the same mask, while unselected channels retain their original outputs and cache entries.
Subsequent decoding uses the model's original convolution updates.
For fixed-budget evaluation, we set $k_{\mathrm{pre}}=k$ and keep the budget fixed throughout generation.
Together, recurrent-output correction and selective convolution replacement suppress tracked boundary contributions and reduce their local convolutional propagation without updating model parameters.
This extension preserves the principle of budget-based head selection and boundary intervention while adapting its implementation to the hybrid attention architecture.

We evaluate Qwen3.5-4B on a 100-example subset of the MMMU
validation set, varying $k$ from 0 to 1.0.
As shown in Fig.~\ref{fig:reasoning_effort_analysis}(c),
increasing $k$ produces progressively longer generations,
accompanied by an overall improvement in accuracy.
Together with the preceding textual-model analysis,
these results support the transfer of boundary-based
reasoning-effort control applicability across the evaluated modalities and architectures. Appendix~A.8 reports complementary
fixed-budget sweeps on DeepSeek-R1-Distill-Qwen-1.5B and Qwen3.5-9B.

\section{Reasoning-effort Control for Inference and Reinforcement Learning}
\label{sec:method}

Building on the reasoning-effort interface established in
Sec.~\ref{sec:intrinsic_controllability}, we develop two applications
for inference and reinforcement learning.
For inference, we dynamically adjust the intervention budget using
generation uncertainty.
For reinforcement learning, we mix native thinking rollouts with
rollouts generated under a fixed intervention budget to introduce
reasoning-effort diversity.

\subsection{Uncertainty-Guided Dynamic effort Control}
\label{sec:dynamic_effort_control}

\begin{algorithm}[t]
\caption{Uncertainty-Guided Reasoning-effort Control}
\label{alg:dynamic_effort_control}
\small

\algrenewcommand\alglinenumber[1]{\scriptsize #1:}

\begin{algorithmic}[1]
\Require Input prefix $z$; boundary positions $\mathcal{B}$;
head-selection map $\mathcal{H}(\cdot)$;
initial budget $k_{\mathrm{init}}$ and entropy increment
$\Delta_{\mathrm{init}}^{+}$.

\Ensure Generated response $y$.

\State Initialize $y\gets\emptyset$, $t\gets1$,
and $k_1\gets k_{\mathrm{init}}$.

\While{generation has not terminated}

    \State Select the heads $\mathcal{H}(k_t)$
    using Eq.~\eqref{eq:head_selection}.

    \State Mask attention to $\mathcal{B}$ in these heads
    using Eq.~\eqref{eq:boundary_logit_suppression}.

    \State Generate window $W_t$ autoregressively from $(z,y)$
    with fixed budget $k_t$, until a newline or termination;
    record token entropy $H_i$ and probability margin $M_i$.

    \State Append $W_t$ to $y$.

    \If{generation has terminated}
        \State \textbf{break}
    \EndIf

    \State Compute the window means $\bar{H}_t$ and $\bar{M}_t$.

    \State Set
    $\Delta_t^{+}\gets\max(\bar{H}_t-\bar{H}_{t-1},0)$
    for $t>1$; otherwise, set
    $\Delta_t^{+}\gets\Delta_{\mathrm{init}}^{+}$.

    \State Normalize the signals and compute the uncertainty
    score $s_t$ using Eq.~\eqref{eq:combined_uncertainty}.

    \State Compute the next-window budget $k_{t+1}$
    using Eq.~\eqref{eq:target_suppression_budget}.

    \State $t\gets t+1$.

\EndWhile

\State \Return $y$.
\end{algorithmic}
\end{algorithm}

As illustrated in Fig.~\ref{fig:method}(b), we build an uncertainty-guided controller. A fixed suppression budget cannot adapt to changing reasoning demands during generation. We therefore use generation uncertainty as an online signal to regulate the intervention strength: higher or increasing uncertainty induces stronger boundary suppression to encourage further reasoning, whereas lower uncertainty leads to weaker intervention.

The controller updates once per newline-delimited reasoning window. Following prior work~\cite{prm_origin}, we partition the reasoning process by newlines and denote the generated segment between two consecutive newlines by $W_t$, as shown in Fig.~\ref{fig:method}(b). For token $i$ in this segment, let $p_i(v)$ denote its predictive distribution. Its entropy is $H_i=-\sum_v p_i(v)\log p_i(v)$. Let $p_i^{(1)}$ and $p_i^{(2)}$ be the two highest token probabilities; the top-1/top-2 margin is $M_i=p_i^{(1)}-p_i^{(2)}$.

At the end of each window, we aggregate three complementary uncertainty signals. The mean entropy $\bar{H}_t=|W_t|^{-1}\sum_{i\in W_t}H_i$ captures the overall predictive uncertainty, while its positive increment $\Delta_t^{+}=\max(\bar{H}_t-\bar{H}_{t-1},0)$ captures increases in uncertainty relative to the preceding window. We additionally compute the mean probability margin $\bar{M}_t=|W_t|^{-1}\sum_{i\in W_t}M_i$, where a smaller value indicates greater ambiguity between competing predictions.

Because the scales of these signals vary across models, we perform lightweight calibration once for each model, reusing the same 100 MATH training questions. Calibration follows the same model configuration as downstream inference. We collect $\bar{H}_t$, $\Delta_t^{+}$, and $\bar{M}_t$ over all valid reasoning windows under a fixed weak suppression budget of $k=0.1$.

To reduce sensitivity to outlier windows, we use robust quantiles to determine the normalization ranges. Specifically, the 10th and 90th percentiles define the lower and upper bounds $H_{\mathrm{lo}}$ and $H_{\mathrm{hi}}$ for mean entropy, as well as $M_{\mathrm{lo}}$ and $M_{\mathrm{hi}}$ for mean margin, while the 90th percentile defines the upper bound $\Delta_{\mathrm{hi}}$ for positive entropy increments.

At inference time, we use the clipped normalization function $\mathcal{N}(x;a,b)=\operatorname{clip}((x-a)/(b-a),0,1)$. The normalized entropy is defined as $z_H=\mathcal{N}(\bar{H}_t;H_{\mathrm{lo}},H_{\mathrm{hi}})$. Since a smaller probability margin indicates greater uncertainty, we define $z_M=1-\mathcal{N}(\bar{M}_t;M_{\mathrm{lo}},M_{\mathrm{hi}})$. The positive entropy increment is normalized as $z_{\Delta}=\operatorname{clip}(\Delta_t^{+}/\Delta_{\mathrm{hi}},0,1)$. We then combine the three normalized signals into a unified uncertainty score:
\begin{equation}
s_t
=
0.5z_H
+
0.3z_{\Delta}
+
0.2z_M.
\label{eq:combined_uncertainty}
\end{equation}

The uncertainty score is then converted into the suppression budget for the next reasoning window. We first apply an uncertainty threshold $\tau$ and rescale the remaining uncertainty as $u_t=\operatorname{clip}((s_t-\tau)/(1-\tau),0,1)$. The target suppression budget is computed as
\begin{equation}
k_{t+1}
=
\alpha
\frac{1-\exp(-\beta u_t)}
{1-\exp(-\beta)}.
\label{eq:target_suppression_budget}
\end{equation}
Here, $\tau$ determines the uncertainty level at which stronger intervention is activated, $\alpha$ specifies the maximum suppression budget, and $\beta$ controls the curvature of the mapping. The saturating form increases the intervention strength with uncertainty while bounding its maximum magnitude. The updated budget $k_{t+1}$ is applied to the next window. Algorithm~\ref{alg:dynamic_effort_control}
summarizes the resulting decoding procedure. The initial budget
$k_{\mathrm{init}}$, the first-window entropy increment
$\Delta_{\mathrm{init}}^{+}$, and the remaining implementation
details are specified in Appendix~A.1.

\subsection{effort-Diverse Rollout Sampling}
\label{sec:effort_diverse_rollouts}

As shown in Fig.~\ref{fig:method}(c), the reasoning-effort interface can also enhance rollout diversity during reinforcement learning. Standard reasoning reinforcement learning repeatedly samples under the same native thinking mode and relies primarily on stochastic decoding for trajectory diversity. We instead introduce a fixed-effort intervention to construct mixed rollouts without increasing their total number.

Specifically, for each input $x$, we replace the original eight thinking-mode rollouts with four native thinking rollouts and four rollouts generated with a fixed suppression budget of $k=0.9$:
\begin{equation}
y_i^{\mathrm{effort}}\sim\pi_{\theta}(\cdot\mid x,k=0.9),
\quad i=1,\ldots,4.
\label{eq:effort_controlled_rollouts}
\end{equation}
This mixed sampling preserves stochastic diversity while introducing structured trajectory diversity through differences in reasoning effort.
After collecting the mixed rollouts, we train the model in native thinking mode using both rollout types. Native thinking rollouts remain unchanged, whereas effort-controlled rollouts are reconstructed by replacing the non-thinking prefix with the native thinking prefix and moving the continuation cue $c$ to the beginning of the response. The reconstructed responses are retokenized and truncated to the prescribed response-length limit, without inserting an additional \texttt{</think>} token. Both rollout types follow the same reward criteria. We evaluate old-policy, current-policy, and reference-policy log-probabilities in native thinking mode without suppression, with temperature and presence-penalty settings matched to sampling. To limit the influence of sampling--training distribution mismatch, we apply token-level filtering to both native thinking and effort-controlled rollouts. Specifically, let $\ell_i^{\mathrm{old}}$ denote the old-policy log-probability recomputed in the training and $\ell_i^{\mathrm{rollout}}$ the corresponding token log-probability recorded under the actual rollout-generation conditions. Before optimization, we compute
\begin{equation}
w_i
=
\exp\!\left(
\ell_i^{\mathrm{old}}
-
\ell_i^{\mathrm{rollout}}
\right).
\label{eq:rollout_consistency_ratio}
\end{equation}
A token contributes to the policy-gradient update only when both log-probabilities are finite and $w_i \in [0.8,1.2]$; otherwise, its policy-gradient contribution is masked out. This additional filter operates alongside standard PPO clipping: the PPO ratio uses the current-policy probability divided by the recomputed old-policy probability, with a clipping threshold of $0.2$. Reference KL regularization uses an independent mask and is unaffected by the token-level filter.

\section{Experiments}

\providecolor{myyellow}{RGB}{184,80,40}
\providecolor{myblue}{RGB}{46,117,145}
\begin{table*}[!t]
\begingroup
\setlength{\abovecaptionskip}{4pt}
\caption{Main results on textual reasoning. GSM8K/MATH500 use Avg@1; others use Avg@3. changes below are relative to Base: \textcolor{myyellow}{accuracy (pp)}, \textcolor{myblue}{tokens (\%)}. All AES values use the corresponding native-thinking Base as reference. Macro Avg averages each metric over all five benchmarks and is reported only for complete rows. Bold indicates the best values within each backbone.}
\label{tab:text_main_results}
\centering
\fontsize{7.5}{7.8}\selectfont
\setlength{\tabcolsep}{2.7pt}
\renewcommand{\arraystretch}{1.58}
\setlength{\aboverulesep}{1.2pt}\setlength{\belowrulesep}{1.2pt}
\setlength{\lightrulewidth}{0.35pt}
\def\MetricCell#1#2{\raisebox{-2.5pt}{\shortstack[c]{#1\\[-1.6pt]{\fontsize{5.5}{5.7}\selectfont #2}}}}
\def\MetricHeader#1#2{\shortstack{\textbf{#1}\\[-1pt]#2}}
\setbox0=\hbox{\begin{tabular}{@{}c|l|ccc|ccc|ccc|ccc|ccc|ccc@{}}
\toprule[1.2pt]
\multirow{2}{*}{\textbf{Model}} & \multirow{2}{*}{\textbf{Method}} & \multicolumn{3}{c|}{\textbf{GSM8K}} & \multicolumn{3}{c|}{\textbf{MATH500}} & \multicolumn{3}{c|}{\textbf{AIME 2024}} & \multicolumn{3}{c|}{\textbf{AIME 2025}} & \multicolumn{3}{c|}{\textbf{AMC 2023}} & \multicolumn{3}{c}{\textbf{Macro Avg}} \\[-2pt]
 & & \textbf{Acc.}$\uparrow$ & \textbf{Tok.}$\downarrow$ & \textbf{AES}$\uparrow$ & \textbf{Acc.}$\uparrow$ & \textbf{Tok.}$\downarrow$ & \textbf{AES}$\uparrow$ & \textbf{Acc.}$\uparrow$ & \textbf{Tok.}$\downarrow$ & \textbf{AES}$\uparrow$ & \textbf{Acc.}$\uparrow$ & \textbf{Tok.}$\downarrow$ & \textbf{AES}$\uparrow$ & \textbf{Acc.}$\uparrow$ & \textbf{Tok.}$\downarrow$ & \textbf{AES}$\uparrow$ & \textbf{Acc.}$\uparrow$ & \textbf{Tok.}$\downarrow$ & \textbf{AES}$\uparrow$ \\[-2pt]
\midrule
\multirow{7}{*}{\shortstack{\textbf{DS-Qwen}\\\textbf{1.5B}}} & Base & 77.6 & 1193 & 0.00 & 82.2 & 4723 & 0.00 & 26.7 & 11941 & 0.00 & 23.3 & 11879 & 0.00 & 67.5 & 7729 & 0.00 & 55.5 & 7493 & 0.00 \\
 & DEER & \MetricCell{74.7}{(\textcolor{myyellow}{-2.9})} & \MetricCell{984}{(\textcolor{myblue}{-18\%})} & -0.01 & \MetricCell{67.8}{(\textcolor{myyellow}{-14.4})} & \MetricCell{2497}{(\textcolor{myblue}{-47\%})} & -0.40 & \MetricCell{23.3}{(\textcolor{myyellow}{-3.4})} & \MetricCell{9557}{(\textcolor{myblue}{-20\%})} & -0.44 & \MetricCell{10.0}{(\textcolor{myyellow}{-13.3})} & \MetricCell{9281}{(\textcolor{myblue}{-22\%})} & -2.64 & \MetricCell{60.0}{(\textcolor{myyellow}{-7.5})} & \MetricCell{5496}{(\textcolor{myblue}{-29\%})} & -0.27 & \MetricCell{47.2}{(\textcolor{myyellow}{-8.3})} & \MetricCell{\textbf{5563}}{(\textcolor{myblue}{-26\%})} & -0.75 \\
 & ThinkSwitcher & \MetricCell{\textbf{84.7}}{(\textcolor{myyellow}{+7.1})} & \MetricCell{2114}{(\textcolor{myblue}{+77\%})} & -0.50 & \MetricCell{82.4}{(\textcolor{myyellow}{+0.2})} & \MetricCell{4544}{(\textcolor{myblue}{-4\%})} & 0.05 & \MetricCell{23.3}{(\textcolor{myyellow}{-3.4})} & \MetricCell{\textbf{8192}}{(\textcolor{myblue}{-31\%})} & -0.32 & \MetricCell{\textbf{28.3}}{(\textcolor{myyellow}{+5.0})} & \MetricCell{\textbf{6689}}{(\textcolor{myblue}{-44\%})} & \textbf{1.08} & -- & -- & -- & -- & -- & -- \\
 & SAT & \MetricCell{77.3}{(\textcolor{myyellow}{-0.3})} & \MetricCell{\textbf{564}}{(\textcolor{myblue}{-53\%})} & 0.51 & \MetricCell{82.4}{(\textcolor{myyellow}{+0.2})} & \MetricCell{3230}{(\textcolor{myblue}{-32\%})} & 0.32 & \MetricCell{26.7}{(\textcolor{myyellow}{+0.0})} & \MetricCell{10893}{(\textcolor{myblue}{-9\%})} & 0.09 & \MetricCell{20.0}{(\textcolor{myyellow}{-3.3})} & \MetricCell{9455}{(\textcolor{myblue}{-20\%})} & -0.50 & \MetricCell{68.3}{(\textcolor{myyellow}{+0.8})} & \MetricCell{6642}{(\textcolor{myblue}{-14\%})} & 0.18 & \MetricCell{54.9}{(\textcolor{myyellow}{-0.5})} & \MetricCell{6157}{(\textcolor{myblue}{-18\%})} & 0.12 \\
 & ASC & \MetricCell{75.4}{(\textcolor{myyellow}{-2.2})} & \MetricCell{684}{(\textcolor{myblue}{-43\%})} & 0.28 & \MetricCell{70.4}{(\textcolor{myyellow}{-11.8})} & \MetricCell{\textbf{2133}}{(\textcolor{myblue}{-55\%})} & -0.17 & -- & -- & -- & -- & -- & -- & -- & -- & -- & -- & -- & -- \\
 & CREST
 & \MetricCell{77.3}{(\textcolor{myyellow}{-0.3})}
 & \MetricCell{742}{(\textcolor{myblue}{-38\%})}
 & 0.36
 & \MetricCell{\textbf{84.0}}{(\textcolor{myyellow}{+1.8})}
 & \MetricCell{4074}{(\textcolor{myblue}{-14\%})}
 & 0.20
 & \MetricCell{26.7}{(\textcolor{myyellow}{+0.0})}
 & \MetricCell{11175}{(\textcolor{myblue}{-6\%})}
 & 0.06
 & \MetricCell{21.1}{(\textcolor{myyellow}{-2.2})}
 & \MetricCell{11438}{(\textcolor{myblue}{-4\%})}
 & -0.43
 & \MetricCell{75.8}{(\textcolor{myyellow}{+8.3})}
 & \MetricCell{6530}{(\textcolor{myblue}{-16\%})}
 & 0.53
 & \MetricCell{57.0}{(\textcolor{myyellow}{+1.5})}
 & \MetricCell{6792}{(\textcolor{myblue}{-9\%})}
 & 0.14 \\
 & \cellcolor{gray!10}\textbf{Ours} & \cellcolor{gray!10}\MetricCell{82.8}{(\textcolor{myyellow}{+5.2})} & \cellcolor{gray!10}\MetricCell{695}{(\textcolor{myblue}{-42\%})} & \cellcolor{gray!10}\textbf{0.62} & \cellcolor{gray!10}\MetricCell{83.2}{(\textcolor{myyellow}{+1.0})} & \cellcolor{gray!10}\MetricCell{3084}{(\textcolor{myblue}{-35\%})} & \cellcolor{gray!10}\textbf{0.38} & \cellcolor{gray!10}\MetricCell{\textbf{32.2}}{(\textcolor{myyellow}{+5.5})} & \cellcolor{gray!10}\MetricCell{10435}{(\textcolor{myblue}{-13\%})} & \cellcolor{gray!10}\textbf{0.74} & \cellcolor{gray!10}\MetricCell{23.3}{(\textcolor{myyellow}{+0.0})} & \cellcolor{gray!10}\MetricCell{10378}{(\textcolor{myblue}{-13\%})} & \cellcolor{gray!10}0.13 & \cellcolor{gray!10}\MetricCell{\textbf{76.7}}{(\textcolor{myyellow}{+9.2})} & \cellcolor{gray!10}\MetricCell{\textbf{4966}}{(\textcolor{myblue}{-36\%})} & \cellcolor{gray!10}\textbf{0.77} & \cellcolor{gray!10}\MetricCell{\textbf{59.6}}{(\textcolor{myyellow}{+4.2})} & \cellcolor{gray!10}\MetricCell{5912}{(\textcolor{myblue}{-21\%})} & \cellcolor{gray!10}\textbf{0.53} \\
\midrule

\multirow{9}{*}{\shortstack{\textbf{DS-Qwen}\\\textbf{7B}}} & Base & 89.9 & 532 & 0.00 & 92.8 & 3537 & 0.00 & 50.0 & 12662 & 0.00 & 30.0 & 11028 & 0.00 & 87.5 & 6366 & 0.00 & 70.0 & 6825 & 0.00 \\
 & DEER & \MetricCell{90.6}{(\textcolor{myyellow}{+0.7})} & \MetricCell{917}{(\textcolor{myblue}{+72\%})} & -0.70 & \MetricCell{89.8}{(\textcolor{myyellow}{-3.0})} & \MetricCell{2143}{(\textcolor{myblue}{-39\%})} & 0.23 & \MetricCell{49.2}{(\textcolor{myyellow}{-0.8})} & \MetricCell{9839}{(\textcolor{myblue}{-22\%})} & 0.14 & \MetricCell{36.7}{(\textcolor{myyellow}{+6.7})} & \MetricCell{7257}{(\textcolor{myblue}{-34\%})} & 1.01 & \MetricCell{85.0}{(\textcolor{myyellow}{-2.5})} & \MetricCell{4451}{(\textcolor{myblue}{-30\%})} & 0.16 & \MetricCell{70.3}{(\textcolor{myyellow}{+0.2})} & \MetricCell{4921}{(\textcolor{myblue}{-28\%})} & 0.17 \\
 & CGRS & -- & -- & -- & \MetricCell{87.6}{(\textcolor{myyellow}{-5.2})} & \MetricCell{1867}{(\textcolor{myblue}{-47\%})} & 0.19 & \MetricCell{\textbf{52.2}}{(\textcolor{myyellow}{+2.2})} & \MetricCell{7597}{(\textcolor{myblue}{-40\%})} & \textbf{0.53} & -- & -- & -- & \MetricCell{88.3}{(\textcolor{myyellow}{+0.8})} & \MetricCell{3406}{(\textcolor{myblue}{-46\%})} & \textbf{0.49} & -- & -- & -- \\
 & ThinkSwitcher
 & \MetricCell{\textbf{92.5}}{(\textcolor{myyellow}{+2.6})}
 & \MetricCell{1389}{(\textcolor{myblue}{+161\%})}
 & -1.52
 & \MetricCell{91.3}{(\textcolor{myyellow}{-1.5})}
 & \MetricCell{3495}{(\textcolor{myblue}{-1\%})}
 & -0.07
 & \MetricCell{48.3}{(\textcolor{myyellow}{-1.7})}
 & \MetricCell{7936}{(\textcolor{myblue}{-37\%})}
 & 0.20
 & \MetricCell{37.5}{(\textcolor{myyellow}{+7.5})}
 & \MetricCell{\textbf{6955}}{(\textcolor{myblue}{-37\%})}
 & 1.12
 & -- & -- & -- & -- & -- & -- \\
 & SAT & \MetricCell{89.3}{(\textcolor{myyellow}{-0.6})} & \MetricCell{\textbf{385}}{(\textcolor{myblue}{-28\%})} & \textbf{0.24} & \MetricCell{92.8}{(\textcolor{myyellow}{+0.0})} & \MetricCell{2237}{(\textcolor{myblue}{-37\%})} & 0.37 & \MetricCell{51.1}{(\textcolor{myyellow}{+1.1})} & \MetricCell{8336}{(\textcolor{myblue}{-34\%})} & 0.41 & \MetricCell{36.7}{(\textcolor{myyellow}{+6.7})} & \MetricCell{9496}{(\textcolor{myblue}{-14\%})} & 0.81 & \MetricCell{88.3}{(\textcolor{myyellow}{+0.8})} & \MetricCell{3642}{(\textcolor{myblue}{-43\%})} & 0.46 & \MetricCell{71.6}{(\textcolor{myyellow}{+1.6})} & \MetricCell{4819}{(\textcolor{myblue}{-29\%})} & 0.46 \\
 & ASC & \MetricCell{88.8}{(\textcolor{myyellow}{-1.1})} & \MetricCell{508}{(\textcolor{myblue}{-5\%})} & -0.02 & \MetricCell{88.8}{(\textcolor{myyellow}{-4.0})} & \MetricCell{\textbf{1221}}{(\textcolor{myblue}{-65\%})} & \textbf{0.44} & -- & -- & -- & -- & -- & -- & -- & -- & -- & -- & -- & -- \\
 & Mid-Think & -- & -- & -- & \MetricCell{74.6}{(\textcolor{myyellow}{-18.2})} & \MetricCell{1655}{(\textcolor{myblue}{-53\%})} & -0.45 & -- & -- & -- & -- & -- & -- & -- & -- & -- & -- & -- & -- \\
 & CREST
 & \MetricCell{87.3}{(\textcolor{myyellow}{-2.6})}
 & \MetricCell{515}{(\textcolor{myblue}{-3\%})}
 & -0.11
 & \MetricCell{91.0}{(\textcolor{myyellow}{-1.8})}
 & \MetricCell{2755}{(\textcolor{myblue}{-22\%})}
 & 0.12
 & \MetricCell{48.9}{(\textcolor{myyellow}{-1.1})}
 & \MetricCell{8344}{(\textcolor{myblue}{-34\%})}
 & 0.23
 & \MetricCell{38.9}{(\textcolor{myyellow}{+8.9})}
 & \MetricCell{9126}{(\textcolor{myblue}{-17\%})}
 & 1.06
 & \MetricCell{\textbf{90.0}}{(\textcolor{myyellow}{+2.5})}
 & \MetricCell{4300}{(\textcolor{myblue}{-32\%})}
 & 0.41
 & \MetricCell{71.2}{(\textcolor{myyellow}{+1.2})}
 & \MetricCell{5008}{(\textcolor{myblue}{-27\%})}
 & 0.34 \\
 & \cellcolor{gray!10}\textbf{Ours} & \cellcolor{gray!10}\MetricCell{90.5}{(\textcolor{myyellow}{+0.6})} & \cellcolor{gray!10}\MetricCell{511}{(\textcolor{myblue}{-4\%})} & \cellcolor{gray!10}0.06 & \cellcolor{gray!10}\MetricCell{\textbf{93.0}}{(\textcolor{myyellow}{+0.2})} & \cellcolor{gray!10}\MetricCell{2118}{(\textcolor{myblue}{-40\%})} & \cellcolor{gray!10}0.41 & \cellcolor{gray!10}\MetricCell{48.9}{(\textcolor{myyellow}{-1.1})} & \cellcolor{gray!10}\MetricCell{\textbf{7342}}{(\textcolor{myblue}{-42\%})} & \cellcolor{gray!10}0.31 & \cellcolor{gray!10}\MetricCell{\textbf{43.3}}{(\textcolor{myyellow}{+13.3})} & \cellcolor{gray!10}\MetricCell{10278}{(\textcolor{myblue}{-7\%})} & \cellcolor{gray!10}\textbf{1.40} & \cellcolor{gray!10}\MetricCell{85.8}{(\textcolor{myyellow}{-1.7})} & \cellcolor{gray!10}\MetricCell{\textbf{3319}}{(\textcolor{myblue}{-48\%})} & \cellcolor{gray!10}0.38 & \cellcolor{gray!10}\MetricCell{\textbf{72.3}}{(\textcolor{myyellow}{+2.3})} & \cellcolor{gray!10}\MetricCell{\textbf{4714}}{(\textcolor{myblue}{-31\%})} & \cellcolor{gray!10}\textbf{0.51} \\
\midrule
\multirow{5}{*}{\shortstack{\textbf{DS-Qwen}\\\textbf{14B}}} & Base & 94.9 & 1122 & 0.00 & 94.4 & 3539 & 0.00 & 60.0 & 10343 & 0.00 & 36.7 & 11002 & 0.00 & 92.5 & 5333 & 0.00 & 75.7 & 6268 & 0.00 \\
 & DEER & \MetricCell{93.3}{(\textcolor{myyellow}{-1.6})} & \MetricCell{1040}{(\textcolor{myblue}{-7\%})} & -0.01 & \MetricCell{89.8}{(\textcolor{myyellow}{-4.6})} & \MetricCell{2577}{(\textcolor{myblue}{-27\%})} & 0.03 & \MetricCell{\textbf{68.4}}{(\textcolor{myyellow}{+8.4})} & \MetricCell{8115}{(\textcolor{myblue}{-22\%})} & \textbf{0.64} & \MetricCell{36.7}{(\textcolor{myyellow}{+0.0})} & \MetricCell{10125}{(\textcolor{myblue}{-8\%})} & 0.08 & \MetricCell{85.0}{(\textcolor{myyellow}{-7.5})} & \MetricCell{4240}{(\textcolor{myblue}{-20\%})} & -0.20 & \MetricCell{74.6}{(\textcolor{myyellow}{-1.1})} & \MetricCell{5219}{(\textcolor{myblue}{-17\%})} & 0.11 \\
 & ThinkSwitcher & \MetricCell{94.3}{(\textcolor{myyellow}{-0.6})} & \MetricCell{1042}{(\textcolor{myblue}{-7\%})} & 0.04 & \MetricCell{92.7}{(\textcolor{myyellow}{-1.7})} & \MetricCell{3572}{(\textcolor{myblue}{+1\%})} & -0.10 & \MetricCell{60.4}{(\textcolor{myyellow}{+0.4})} & \MetricCell{\textbf{8044}}{(\textcolor{myblue}{-22\%})} & 0.24 & \MetricCell{\textbf{42.5}}{(\textcolor{myyellow}{+5.8})} & \MetricCell{10065}{(\textcolor{myblue}{-9\%})} & \textbf{0.56} & -- & -- & -- & -- & -- & -- \\
 & SAT & \MetricCell{95.2}{(\textcolor{myyellow}{+0.3})} & \MetricCell{621}{(\textcolor{myblue}{-45\%})} & 0.46 & \MetricCell{94.8}{(\textcolor{myyellow}{+0.4})} & \MetricCell{2515}{(\textcolor{myblue}{-29\%})} & 0.30 & \MetricCell{62.2}{(\textcolor{myyellow}{+2.2})} & \MetricCell{8413}{(\textcolor{myblue}{-19\%})} & 0.30 & \MetricCell{38.9}{(\textcolor{myyellow}{+2.2})} & \MetricCell{\textbf{8912}}{(\textcolor{myblue}{-19\%})} & 0.37 & \MetricCell{\textbf{93.3}}{(\textcolor{myyellow}{+0.8})} & \MetricCell{4582}{(\textcolor{myblue}{-14\%})} & 0.17 & \MetricCell{76.9}{(\textcolor{myyellow}{+1.2})} & \MetricCell{\textbf{5009}}{(\textcolor{myblue}{-20\%})} & 0.32 \\
 & \cellcolor{gray!10}\textbf{Ours} & \cellcolor{gray!10}\MetricCell{\textbf{95.5}}{(\textcolor{myyellow}{+0.6})} & \cellcolor{gray!10}\MetricCell{\textbf{549}}{(\textcolor{myblue}{-51\%})} & \cellcolor{gray!10}\textbf{0.53} & \cellcolor{gray!10}\MetricCell{\textbf{95.2}}{(\textcolor{myyellow}{+0.8})} & \cellcolor{gray!10}\MetricCell{\textbf{2437}}{(\textcolor{myblue}{-31\%})} & \cellcolor{gray!10}\textbf{0.34} & \cellcolor{gray!10}\MetricCell{64.4}{(\textcolor{myyellow}{+4.4})} & \cellcolor{gray!10}\MetricCell{9695}{(\textcolor{myblue}{-6\%})} & \cellcolor{gray!10}0.28 & \cellcolor{gray!10}\MetricCell{40.0}{(\textcolor{myyellow}{+3.3})} & \cellcolor{gray!10}\MetricCell{10020}{(\textcolor{myblue}{-9\%})} & \cellcolor{gray!10}0.36 & \cellcolor{gray!10}\MetricCell{\textbf{93.3}}{(\textcolor{myyellow}{+0.8})} & \cellcolor{gray!10}\MetricCell{\textbf{4135}}{(\textcolor{myblue}{-22\%})} & \cellcolor{gray!10}\textbf{0.25} & \cellcolor{gray!10}\MetricCell{\textbf{77.7}}{(\textcolor{myyellow}{+2.0})} & \cellcolor{gray!10}\MetricCell{5367}{(\textcolor{myblue}{-14\%})} & \cellcolor{gray!10}\textbf{0.35} \\
\midrule
\multirow{5}{*}{\shortstack{\textbf{Qwen3}\\\textbf{4B}}} & Base & 95.1 & 2136 & 0.00 & 95.0 & 4823 & 0.00 & 60.0 & 12662 & 0.00 & 50.0 & 12720 & 0.00 & 92.5 & 7408 & 0.00 & 78.5 & 7950 & 0.00 \\
 & DEER & \MetricCell{94.5}{(\textcolor{myyellow}{-0.6})} & \MetricCell{1250}{(\textcolor{myblue}{-41\%})} & 0.38 & \MetricCell{92.6}{(\textcolor{myyellow}{-2.4})} & \MetricCell{3214}{(\textcolor{myblue}{-33\%})} & 0.21 & \MetricCell{63.3}{(\textcolor{myyellow}{+3.3})} & \MetricCell{9327}{(\textcolor{myblue}{-26\%})} & 0.43 & \MetricCell{55.0}{(\textcolor{myyellow}{+5.0})} & \MetricCell{12039}{(\textcolor{myblue}{-5\%})} & 0.35 & \MetricCell{87.5}{(\textcolor{myyellow}{-5.0})} & \MetricCell{4906}{(\textcolor{myblue}{-34\%})} & 0.07 & \MetricCell{78.6}{(\textcolor{myyellow}{+0.1})} & \MetricCell{6147}{(\textcolor{myblue}{-23\%})} & 0.29 \\
 & CGRS & -- & -- & -- & \MetricCell{91.3}{(\textcolor{myyellow}{-3.7})} & \MetricCell{\textbf{2704}}{(\textcolor{myblue}{-44\%})} & 0.24 & \MetricCell{56.7}{(\textcolor{myyellow}{-3.3})} & \MetricCell{\textbf{7893}}{(\textcolor{myblue}{-38\%})} & 0.10 & -- & -- & -- & \MetricCell{86.7}{(\textcolor{myyellow}{-5.8})} & \MetricCell{\textbf{4351}}{(\textcolor{myblue}{-41\%})} & 0.10 & -- & -- & -- \\
 & SAT & \MetricCell{95.1}{(\textcolor{myyellow}{+0.0})} & \MetricCell{845}{(\textcolor{myblue}{-60\%})} & 0.60 & \MetricCell{95.6}{(\textcolor{myyellow}{+0.6})} & \MetricCell{2833}{(\textcolor{myblue}{-41\%})} & 0.43 & \MetricCell{61.1}{(\textcolor{myyellow}{+1.1})} & \MetricCell{9184}{(\textcolor{myblue}{-27\%})} & 0.33 & \MetricCell{\textbf{56.6}}{(\textcolor{myyellow}{+6.6})} & \MetricCell{10228}{(\textcolor{myblue}{-20\%})} & \textbf{0.59} & \MetricCell{93.3}{(\textcolor{myyellow}{+0.8})} & \MetricCell{5145}{(\textcolor{myblue}{-31\%})} & 0.33 & \MetricCell{80.3}{(\textcolor{myyellow}{+1.8})} & \MetricCell{5647}{(\textcolor{myblue}{-29\%})} & 0.46 \\
 & \cellcolor{gray!10}\textbf{Ours} & \cellcolor{gray!10}\MetricCell{\textbf{95.3}}{(\textcolor{myyellow}{+0.2})} & \cellcolor{gray!10}\MetricCell{\textbf{831}}{(\textcolor{myblue}{-61\%})} & \cellcolor{gray!10}\textbf{0.62} & \cellcolor{gray!10}\MetricCell{\textbf{96.4}}{(\textcolor{myyellow}{+1.4})} & \cellcolor{gray!10}\MetricCell{2796}{(\textcolor{myblue}{-42\%})} & \cellcolor{gray!10}\textbf{0.46} & \cellcolor{gray!10}\MetricCell{\textbf{66.7}}{(\textcolor{myyellow}{+6.7})} & \cellcolor{gray!10}\MetricCell{9287}{(\textcolor{myblue}{-27\%})} & \cellcolor{gray!10}\textbf{0.60} & \cellcolor{gray!10}\MetricCell{53.3}{(\textcolor{myyellow}{+3.3})} & \cellcolor{gray!10}\MetricCell{\textbf{9831}}{(\textcolor{myblue}{-23\%})} & \cellcolor{gray!10}0.43 & \cellcolor{gray!10}\MetricCell{\textbf{95.8}}{(\textcolor{myyellow}{+3.3})} & \cellcolor{gray!10}\MetricCell{5055}{(\textcolor{myblue}{-32\%})} & \cellcolor{gray!10}\textbf{0.42} & \cellcolor{gray!10}\MetricCell{\textbf{81.5}}{(\textcolor{myyellow}{+3.0})} & \cellcolor{gray!10}\MetricCell{\textbf{5560}}{(\textcolor{myblue}{-30\%})} & \cellcolor{gray!10}\textbf{0.51} \\
\midrule
\multirow{6}{*}{\shortstack{\textbf{Qwen3}\\\textbf{8B}}} & Base & \textbf{95.8} & 2152 & 0.00 & 95.6 & 5166 & 0.00 & 66.7 & 12393 & 0.00 & 60.0 & 12835 & 0.00 & 90.0 & 7920 & 0.00 & 81.6 & 8093 & 0.00 \\
 & DEER & \MetricCell{95.2}{(\textcolor{myyellow}{-0.6})} & \MetricCell{1071}{(\textcolor{myblue}{-50\%})} & 0.47 & \MetricCell{92.6}{(\textcolor{myyellow}{-3.0})} & \MetricCell{2732}{(\textcolor{myblue}{-47\%})} & 0.31 & \MetricCell{61.7}{(\textcolor{myyellow}{-5.0})} & \MetricCell{8796}{(\textcolor{myblue}{-29\%})} & -0.08 & \MetricCell{60.0}{(\textcolor{myyellow}{+0.0})} & \MetricCell{12229}{(\textcolor{myblue}{-5\%})} & 0.05 & \MetricCell{92.5}{(\textcolor{myyellow}{+2.5})} & \MetricCell{\textbf{4392}}{(\textcolor{myblue}{-45\%})} & \textbf{0.53} & \MetricCell{80.4}{(\textcolor{myyellow}{-1.2})} & \MetricCell{\textbf{5844}}{(\textcolor{myblue}{-28\%})} & 0.26 \\
 & CGRS & -- & -- & -- & \MetricCell{93.3}{(\textcolor{myyellow}{-2.3})} & \MetricCell{3507}{(\textcolor{myblue}{-32\%})} & 0.20 & \MetricCell{61.1}{(\textcolor{myyellow}{-5.6})} & \MetricCell{\textbf{8792}}{(\textcolor{myblue}{-29\%})} & -0.13 & -- & -- & -- & \MetricCell{89.2}{(\textcolor{myyellow}{-0.8})} & \MetricCell{5595}{(\textcolor{myblue}{-29\%})} & 0.25 & -- & -- & -- \\
 & SAT & \MetricCell{95.5}{(\textcolor{myyellow}{-0.3})} & \MetricCell{879}{(\textcolor{myblue}{-59\%})} & 0.58 & \MetricCell{95.8}{(\textcolor{myyellow}{+0.2})} & \MetricCell{3215}{(\textcolor{myblue}{-38\%})} & 0.38 & \MetricCell{68.9}{(\textcolor{myyellow}{+2.2})} & \MetricCell{9281}{(\textcolor{myblue}{-25\%})} & \textbf{0.35} & \MetricCell{58.9}{(\textcolor{myyellow}{-1.1})} & \MetricCell{\textbf{10909}}{(\textcolor{myblue}{-15\%})} & 0.06 & \MetricCell{90.0}{(\textcolor{myyellow}{+0.0})} & \MetricCell{5062}{(\textcolor{myblue}{-36\%})} & 0.36 & \MetricCell{81.8}{(\textcolor{myyellow}{+0.2})} & \MetricCell{5869}{(\textcolor{myblue}{-27\%})} & 0.35 \\
 & Mid-Think & -- & -- & -- & \MetricCell{92.3}{(\textcolor{myyellow}{-3.3})} & \MetricCell{2753}{(\textcolor{myblue}{-47\%})} & 0.29 & -- & -- & -- & -- & -- & -- & -- & -- & -- & -- & -- & -- \\
 & \cellcolor{gray!10}\textbf{Ours} & \cellcolor{gray!10}\MetricCell{95.5}{(\textcolor{myyellow}{-0.3})} & \cellcolor{gray!10}\MetricCell{\textbf{482}}{(\textcolor{myblue}{-78\%})} & \cellcolor{gray!10}\textbf{0.76} & \cellcolor{gray!10}\MetricCell{\textbf{96.0}}{(\textcolor{myyellow}{+0.4})} & \cellcolor{gray!10}\MetricCell{\textbf{2699}}{(\textcolor{myblue}{-48\%})} & \cellcolor{gray!10}\textbf{0.49} & \cellcolor{gray!10}\MetricCell{\textbf{70.0}}{(\textcolor{myyellow}{+3.3})} & \cellcolor{gray!10}\MetricCell{10777}{(\textcolor{myblue}{-13\%})} & \cellcolor{gray!10}0.28 & \cellcolor{gray!10}\MetricCell{\textbf{61.1}}{(\textcolor{myyellow}{+1.1})} & \cellcolor{gray!10}\MetricCell{11414}{(\textcolor{myblue}{-11\%})} & \cellcolor{gray!10}\textbf{0.17} & \cellcolor{gray!10}\MetricCell{\textbf{93.3}}{(\textcolor{myyellow}{+3.3})} & \cellcolor{gray!10}\MetricCell{4769}{(\textcolor{myblue}{-40\%})} & \cellcolor{gray!10}0.51 & \cellcolor{gray!10}\MetricCell{\textbf{83.2}}{(\textcolor{myyellow}{+1.6})} & \cellcolor{gray!10}\MetricCell{6028}{(\textcolor{myblue}{-26\%})} & \cellcolor{gray!10}\textbf{0.44} \\
\midrule
\multirow{6}{*}{\shortstack{\textbf{Qwen3}\\\textbf{14B}}} & Base & 95.7 & 1660 & 0.00 & 96.2 & 4598 & 0.00 & 73.3 & 11742 & 0.00 & 56.7 & 12820 & 0.00 & 92.5 & 6964 & 0.00 & 82.9 & 7557 & 0.00 \\
 & DEER & \MetricCell{95.3}{(\textcolor{myyellow}{-0.4})} & \MetricCell{840}{(\textcolor{myblue}{-49\%})} & 0.47 & \MetricCell{94.0}{(\textcolor{myyellow}{-2.2})} & \MetricCell{3074}{(\textcolor{myblue}{-33\%})} & 0.22 & \MetricCell{\textbf{76.7}}{(\textcolor{myyellow}{+3.4})} & \MetricCell{\textbf{7619}}{(\textcolor{myblue}{-35\%})} & \textbf{0.49} & \MetricCell{\textbf{66.7}}{(\textcolor{myyellow}{+10.0})} & \MetricCell{11135}{(\textcolor{myblue}{-13\%})} & \textbf{0.66} & \MetricCell{95.0}{(\textcolor{myyellow}{+2.5})} & \MetricCell{4763}{(\textcolor{myblue}{-32\%})} & 0.40 & \MetricCell{\textbf{85.5}}{(\textcolor{myyellow}{+2.7})} & \MetricCell{5486}{(\textcolor{myblue}{-27\%})} & 0.45 \\
 & CGRS & -- & -- & -- & \MetricCell{94.5}{(\textcolor{myyellow}{-1.7})} & \MetricCell{3235}{(\textcolor{myblue}{-30\%})} & 0.21 & \MetricCell{70.0}{(\textcolor{myyellow}{-3.3})} & \MetricCell{8662}{(\textcolor{myblue}{-26\%})} & 0.04 & -- & -- & -- & \MetricCell{93.3}{(\textcolor{myyellow}{+0.8})} & \MetricCell{5076}{(\textcolor{myblue}{-27\%})} & 0.30 & -- & -- & -- \\
 & SAT & \MetricCell{\textbf{96.4}}{(\textcolor{myyellow}{+0.7})} & \MetricCell{767}{(\textcolor{myblue}{-54\%})} & 0.56 & \MetricCell{\textbf{96.6}}{(\textcolor{myyellow}{+0.4})} & \MetricCell{2904}{(\textcolor{myblue}{-37\%})} & 0.38 & \MetricCell{71.1}{(\textcolor{myyellow}{-2.2})} & \MetricCell{9598}{(\textcolor{myblue}{-18\%})} & 0.03 & \MetricCell{61.1}{(\textcolor{myyellow}{+4.4})} & \MetricCell{10630}{(\textcolor{myblue}{-17\%})} & 0.40 & \MetricCell{\textbf{95.8}}{(\textcolor{myyellow}{+3.3})} & \MetricCell{4835}{(\textcolor{myblue}{-31\%})} & 0.41 & \MetricCell{84.2}{(\textcolor{myyellow}{+1.3})} & \MetricCell{5747}{(\textcolor{myblue}{-24\%})} & 0.36 \\
 & Mid-Think & -- & -- & -- & \MetricCell{92.1}{(\textcolor{myyellow}{-4.1})} & \MetricCell{2589}{(\textcolor{myblue}{-44\%})} & 0.22 & -- & -- & -- & -- & -- & -- & -- & -- & -- & -- & -- & -- \\
 & \cellcolor{gray!10}\textbf{Ours} & \cellcolor{gray!10}\MetricCell{95.7}{(\textcolor{myyellow}{+0.0})} & \cellcolor{gray!10}\MetricCell{\textbf{440}}{(\textcolor{myblue}{-73\%})} & \cellcolor{gray!10}\textbf{0.73} & \cellcolor{gray!10}\MetricCell{\textbf{96.6}}{(\textcolor{myyellow}{+0.4})} & \cellcolor{gray!10}\MetricCell{\textbf{2086}}{(\textcolor{myblue}{-55\%})} & \cellcolor{gray!10}\textbf{0.56} & \cellcolor{gray!10}\MetricCell{75.6}{(\textcolor{myyellow}{+2.3})} & \cellcolor{gray!10}\MetricCell{10037}{(\textcolor{myblue}{-15\%})} & \cellcolor{gray!10}0.24 & \cellcolor{gray!10}\MetricCell{57.8}{(\textcolor{myyellow}{+1.1})} & \cellcolor{gray!10}\MetricCell{\textbf{10352}}{(\textcolor{myblue}{-19\%})} & \cellcolor{gray!10}0.25 & \cellcolor{gray!10}\MetricCell{93.3}{(\textcolor{myyellow}{+0.8})} & \cellcolor{gray!10}\MetricCell{\textbf{3147}}{(\textcolor{myblue}{-55\%})} & \cellcolor{gray!10}\textbf{0.57} & \cellcolor{gray!10}\MetricCell{83.8}{(\textcolor{myyellow}{+0.9})} & \cellcolor{gray!10}\MetricCell{\textbf{5212}}{(\textcolor{myblue}{-31\%})} & \cellcolor{gray!10}\textbf{0.47} \\
\bottomrule[1.2pt]
\end{tabular}}
\typeout{TABLE-NATURAL-WIDTH=\the\wd0; TARGET=\the\linewidth}
\makebox[\linewidth][c]{\ifdim\wd0>\linewidth\resizebox{\linewidth}{!}{\box0}\else\box0\fi}
\endgroup
\end{table*}

\begingroup

\providecolor{myyellow}{HTML}{B85C2E}
\providecolor{myblue}{HTML}{2E7591}

\providecolor{myyellow}{RGB}{184,80,40}
\providecolor{myblue}{RGB}{46,117,145}
\begin{table*}[!tp]
\begingroup
\setlength{\abovecaptionskip}{4pt}
\caption{Main results on multimodal reasoning across four representative MMMU disciplines and the full validation set (Overall). Acc.\ denotes Avg@1 (\%); Tok.\ denotes average generation tokens. Changes are relative to Base: \textcolor{myyellow}{accuracy (pp)} and \textcolor{myblue}{tokens (\%)}. AES uses the same Base reference and weighting as the textual results. Bold marks the best values per backbone.}
\label{tab:multimodal_main_results}
\centering
\fontsize{7.5}{7.8}\selectfont
\setlength{\tabcolsep}{3.75pt}
\renewcommand{\arraystretch}{1.58}
\setlength{\aboverulesep}{1.2pt}\setlength{\belowrulesep}{1.2pt}
\setlength{\lightrulewidth}{0.35pt}
\def\MMMetricCell#1#2{\raisebox{-2.5pt}{\shortstack[c]{#1\\[-1.6pt]{\fontsize{5.5}{5.7}\selectfont #2}}}}
\setbox0=\hbox{\begin{tabular}{@{}c|l|ccc|ccc|ccc|ccc|ccc@{}}
\toprule[1.2pt]
\multirow{2}{*}{\textbf{Model}} & \multirow{2}{*}{\textbf{Method}} & \multicolumn{3}{c|}{\textbf{Sociology}} & \multicolumn{3}{c|}{\textbf{DLM}} & \multicolumn{3}{c|}{\textbf{EP}} & \multicolumn{3}{c|}{\textbf{Design}} & \multicolumn{3}{c}{\textbf{Overall}} \\[-2pt]
 & & \textbf{Acc.}$\uparrow$ & \textbf{Tok.}$\downarrow$ & \textbf{AES}$\uparrow$ & \textbf{Acc.}$\uparrow$ & \textbf{Tok.}$\downarrow$ & \textbf{AES}$\uparrow$ & \textbf{Acc.}$\uparrow$ & \textbf{Tok.}$\downarrow$ & \textbf{AES}$\uparrow$ & \textbf{Acc.}$\uparrow$ & \textbf{Tok.}$\downarrow$ & \textbf{AES}$\uparrow$ & \textbf{Acc.}$\uparrow$ & \textbf{Tok.}$\downarrow$ & \textbf{AES}$\uparrow$ \\[-2pt]
\midrule
\multirow{4}{*}{\shortstack{\textbf{Qwen3.5}\\\textbf{2B}}} & Base & 43.33 & 2378.90 & 0.00 & 30.00 & 5433.40 & 0.00 & 50.00 & 21682.93 & 0.00 & 60.00 & 2145.90 & 0.00 & 58.78 & 9848.11 & 0.00 \\
 & TTA & \MMMetricCell{50.00}{(\textcolor{myyellow}{+6.67})} & \MMMetricCell{2735.57}{(\textcolor{myblue}{+15\%})} & 0.31 & \MMMetricCell{26.67}{(\textcolor{myyellow}{-3.33})} & \MMMetricCell{4842.23}{(\textcolor{myblue}{-11\%})} & -0.45 & \MMMetricCell{50.00}{(\textcolor{myyellow}{+0.00})} & \MMMetricCell{17693.87}{(\textcolor{myblue}{-18\%})} & 0.18 & \MMMetricCell{66.67}{(\textcolor{myyellow}{+6.67})} & \MMMetricCell{2285.10}{(\textcolor{myblue}{+6\%})} & 0.27 & \MMMetricCell{59.33}{(\textcolor{myyellow}{+0.55})} & \MMMetricCell{\textbf{8136.40}}{(\textcolor{myblue}{-17\%})} & 0.20 \\
 & DEER & \MMMetricCell{50.00}{(\textcolor{myyellow}{+6.67})} & \MMMetricCell{\textbf{1068.00}}{(\textcolor{myblue}{-55\%})} & 1.01 & \MMMetricCell{\textbf{40.00}}{(\textcolor{myyellow}{+10.00})} & \MMMetricCell{\textbf{3951.13}}{(\textcolor{myblue}{-27\%})} & \textbf{1.27} & \MMMetricCell{70.00}{(\textcolor{myyellow}{+20.00})} & \MMMetricCell{22589.77}{(\textcolor{myblue}{+4\%})} & 1.16 & \MMMetricCell{56.67}{(\textcolor{myyellow}{-3.33})} & \MMMetricCell{\textbf{522.87}}{(\textcolor{myblue}{-76\%})} & 0.48 & \MMMetricCell{56.78}{(\textcolor{myyellow}{-2.00})} & \MMMetricCell{9506.03}{(\textcolor{myblue}{-3\%})} & -0.14 \\
 & \cellcolor{gray!10}\textbf{Ours} & \cellcolor{gray!10}\MMMetricCell{\textbf{53.33}}{(\textcolor{myyellow}{+10.00})} & \cellcolor{gray!10}\MMMetricCell{1165.83}{(\textcolor{myblue}{-51\%})} & \cellcolor{gray!10}\textbf{1.20} & \cellcolor{gray!10}\MMMetricCell{33.33}{(\textcolor{myyellow}{+3.33})} & \cellcolor{gray!10}\MMMetricCell{5316.23}{(\textcolor{myblue}{-2\%})} & \cellcolor{gray!10}0.35 & \cellcolor{gray!10}\MMMetricCell{\textbf{73.33}}{(\textcolor{myyellow}{+23.33})} & \cellcolor{gray!10}\MMMetricCell{\textbf{16463.67}}{(\textcolor{myblue}{-24\%})} & \cellcolor{gray!10}\textbf{1.64} & \cellcolor{gray!10}\MMMetricCell{\textbf{73.33}}{(\textcolor{myyellow}{+13.33})} & \cellcolor{gray!10}\MMMetricCell{2311.43}{(\textcolor{myblue}{+8\%})} & \cellcolor{gray!10}\textbf{0.59} & \cellcolor{gray!10}\MMMetricCell{\textbf{62.56}}{(\textcolor{myyellow}{+3.78})} & \cellcolor{gray!10}\MMMetricCell{8247.22}{(\textcolor{myblue}{-16\%})} & \cellcolor{gray!10}\textbf{0.36} \\
\midrule
\multirow{4}{*}{\shortstack{\textbf{Qwen3.5}\\\textbf{4B}}} & Base & 63.33 & 2848.10 & 0.00 & 46.67 & 6482.93 & 0.00 & 76.67 & 16577.80 & 0.00 & \textbf{80.00} & 2823.87 & 0.00 & 76.22 & 7806.08 & 0.00 \\
 & TTA & \MMMetricCell{70.00}{(\textcolor{myyellow}{+6.67})} & \MMMetricCell{1364.70}{(\textcolor{myblue}{-52\%})} & 0.84 & \MMMetricCell{\textbf{50.00}}{(\textcolor{myyellow}{+3.33})} & \MMMetricCell{5009.40}{(\textcolor{myblue}{-23\%})} & 0.44 & \MMMetricCell{73.33}{(\textcolor{myyellow}{-3.34})} & \MMMetricCell{13389.83}{(\textcolor{myblue}{-19\%})} & -0.03 & \MMMetricCell{\textbf{80.00}}{(\textcolor{myyellow}{+0.00})} & \MMMetricCell{1031.77}{(\textcolor{myblue}{-63\%})} & 0.63 & \MMMetricCell{\textbf{76.56}}{(\textcolor{myyellow}{+0.34})} & \MMMetricCell{6016.21}{(\textcolor{myblue}{-23\%})} & 0.24 \\
 & DEER & \MMMetricCell{56.67}{(\textcolor{myyellow}{-6.66})} & \MMMetricCell{1105.80}{(\textcolor{myblue}{-61\%})} & 0.09 & \MMMetricCell{\textbf{50.00}}{(\textcolor{myyellow}{+3.33})} & \MMMetricCell{\textbf{3846.43}}{(\textcolor{myblue}{-41\%})} & \textbf{0.62} & \MMMetricCell{\textbf{83.33}}{(\textcolor{myyellow}{+6.66})} & \MMMetricCell{15346.10}{(\textcolor{myblue}{-7\%})} & 0.33 & \MMMetricCell{76.67}{(\textcolor{myyellow}{-3.33})} & \MMMetricCell{839.27}{(\textcolor{myblue}{-70\%})} & 0.49 & \MMMetricCell{75.56}{(\textcolor{myyellow}{-0.66})} & \MMMetricCell{5894.07}{(\textcolor{myblue}{-24\%})} & 0.20 \\
 & \cellcolor{gray!10}\textbf{Ours} & \cellcolor{gray!10}\MMMetricCell{\textbf{73.33}}{(\textcolor{myyellow}{+10.00})} & \cellcolor{gray!10}\MMMetricCell{\textbf{709.90}}{(\textcolor{myblue}{-75\%})} & \cellcolor{gray!10}\textbf{1.22} & \cellcolor{gray!10}\MMMetricCell{43.33}{(\textcolor{myyellow}{-3.34})} & \cellcolor{gray!10}\MMMetricCell{4633.47}{(\textcolor{myblue}{-29\%})} & \cellcolor{gray!10}-0.07 & \cellcolor{gray!10}\MMMetricCell{80.00}{(\textcolor{myyellow}{+3.33})} & \cellcolor{gray!10}\MMMetricCell{\textbf{12383.40}}{(\textcolor{myblue}{-25\%})} & \cellcolor{gray!10}\textbf{0.38} & \cellcolor{gray!10}\MMMetricCell{\textbf{80.00}}{(\textcolor{myyellow}{+0.00})} & \cellcolor{gray!10}\MMMetricCell{\textbf{699.13}}{(\textcolor{myblue}{-75\%})} & \cellcolor{gray!10}\textbf{0.75} & \cellcolor{gray!10}\MMMetricCell{76.33}{(\textcolor{myyellow}{+0.11})} & \cellcolor{gray!10}\MMMetricCell{\textbf{5290.30}}{(\textcolor{myblue}{-32\%})} & \cellcolor{gray!10}\textbf{0.33} \\
\midrule
\multirow{4}{*}{\shortstack{\textbf{Qwen3.5}\\\textbf{9B}}} & Base & \textbf{70.00} & 2674.57 & 0.00 & 50.00 & 5998.00 & 0.00 & 83.33 & 15429.33 & 0.00 & 73.33 & 1950.23 & 0.00 & 77.89 & 6961.59 & 0.00 \\
 & TTA & \MMMetricCell{66.67}{(\textcolor{myyellow}{-3.33})} & \MMMetricCell{2263.60}{(\textcolor{myblue}{-15\%})} & -0.08 & \MMMetricCell{\textbf{60.00}}{(\textcolor{myyellow}{+10.00})} & \MMMetricCell{4534.73}{(\textcolor{myblue}{-24\%})} & \textbf{0.84} & \MMMetricCell{83.33}{(\textcolor{myyellow}{+0.00})} & \MMMetricCell{13809.10}{(\textcolor{myblue}{-11\%})} & 0.11 & \MMMetricCell{\textbf{83.33}}{(\textcolor{myyellow}{+10.00})} & \MMMetricCell{2089.53}{(\textcolor{myblue}{+7\%})} & 0.34 & \MMMetricCell{\textbf{78.33}}{(\textcolor{myyellow}{+0.44})} & \MMMetricCell{6171.87}{(\textcolor{myblue}{-11\%})} & 0.13 \\
 & DEER & \MMMetricCell{66.67}{(\textcolor{myyellow}{-3.33})} & \MMMetricCell{1325.37}{(\textcolor{myblue}{-50\%})} & 0.27 & \MMMetricCell{43.33}{(\textcolor{myyellow}{-6.67})} & \MMMetricCell{\textbf{2732.40}}{(\textcolor{myblue}{-54\%})} & -0.12 & \MMMetricCell{\textbf{86.67}}{(\textcolor{myyellow}{+3.34})} & \MMMetricCell{13698.30}{(\textcolor{myblue}{-11\%})} & \textbf{0.23} & \MMMetricCell{76.67}{(\textcolor{myyellow}{+3.34})} & \MMMetricCell{\textbf{941.27}}{(\textcolor{myblue}{-52\%})} & 0.65 & \MMMetricCell{76.33}{(\textcolor{myyellow}{-1.56})} & \MMMetricCell{5532.56}{(\textcolor{myblue}{-21\%})} & 0.11 \\
 & \cellcolor{gray!10}\textbf{Ours} & \cellcolor{gray!10}\MMMetricCell{66.67}{(\textcolor{myyellow}{-3.33})} & \cellcolor{gray!10}\MMMetricCell{\textbf{848.77}}{(\textcolor{myblue}{-68\%})} & \cellcolor{gray!10}\textbf{0.44} & \cellcolor{gray!10}\MMMetricCell{56.67}{(\textcolor{myyellow}{+6.67})} & \cellcolor{gray!10}\MMMetricCell{3744.60}{(\textcolor{myblue}{-38\%})} & \cellcolor{gray!10}0.78 & \cellcolor{gray!10}\MMMetricCell{76.67}{(\textcolor{myyellow}{-6.66})} & \cellcolor{gray!10}\MMMetricCell{\textbf{9994.80}}{(\textcolor{myblue}{-35\%})} & \cellcolor{gray!10}-0.05 & \cellcolor{gray!10}\MMMetricCell{80.00}{(\textcolor{myyellow}{+6.67})} & \cellcolor{gray!10}\MMMetricCell{1002.43}{(\textcolor{myblue}{-49\%})} & \cellcolor{gray!10}\textbf{0.76} & \cellcolor{gray!10}\MMMetricCell{77.67}{(\textcolor{myyellow}{-0.22})} & \cellcolor{gray!10}\MMMetricCell{\textbf{4865.05}}{(\textcolor{myblue}{-30\%})} & \cellcolor{gray!10}\textbf{0.29} \\
\midrule
\multirow{4}{*}{\shortstack{\textbf{InternVL3.5}\\\textbf{2B}}} & Base & 60.00 & 5225.30 & 0.00 & 33.33 & 12339.87 & 0.00 & 33.33 & 21738.97 & 0.00 & 63.33 & 9721.53 & 0.00 & 56.00 & 16778.33 & 0.00 \\
 & TTA & \MMMetricCell{56.67}{(\textcolor{myyellow}{-3.33})} & \MMMetricCell{6587.80}{(\textcolor{myblue}{+26\%})} & -0.54 & \MMMetricCell{36.67}{(\textcolor{myyellow}{+3.34})} & \MMMetricCell{9389.50}{(\textcolor{myblue}{-24\%})} & 0.54 & \MMMetricCell{43.33}{(\textcolor{myyellow}{+10.00})} & \MMMetricCell{18573.07}{(\textcolor{myblue}{-15\%})} & 1.05 & \MMMetricCell{63.33}{(\textcolor{myyellow}{+0.00})} & \MMMetricCell{8056.20}{(\textcolor{myblue}{-17\%})} & 0.17 & \MMMetricCell{56.44}{(\textcolor{myyellow}{+0.44})} & \MMMetricCell{13826.67}{(\textcolor{myblue}{-18\%})} & 0.20 \\
 & DEER & \MMMetricCell{\textbf{63.33}}{(\textcolor{myyellow}{+3.33})} & \MMMetricCell{\textbf{1782.07}}{(\textcolor{myblue}{-66\%})} & \textbf{0.83} & \MMMetricCell{33.33}{(\textcolor{myyellow}{+0.00})} & \MMMetricCell{4338.10}{(\textcolor{myblue}{-65\%})} & 0.65 & \MMMetricCell{46.67}{(\textcolor{myyellow}{+13.34})} & \MMMetricCell{\textbf{10037.27}}{(\textcolor{myblue}{-54\%})} & 1.74 & \MMMetricCell{\textbf{66.67}}{(\textcolor{myyellow}{+3.34})} & \MMMetricCell{689.90}{(\textcolor{myblue}{-93\%})} & \textbf{1.09} & \MMMetricCell{\textbf{57.11}}{(\textcolor{myyellow}{+1.11})} & \MMMetricCell{8254.06}{(\textcolor{myblue}{-51\%})} & 0.57 \\
 & \cellcolor{gray!10}\textbf{Ours} & \cellcolor{gray!10}\MMMetricCell{60.00}{(\textcolor{myyellow}{+0.00})} & \cellcolor{gray!10}\MMMetricCell{2088.43}{(\textcolor{myblue}{-60\%})} & \cellcolor{gray!10}0.60 & \cellcolor{gray!10}\MMMetricCell{\textbf{40.00}}{(\textcolor{myyellow}{+6.67})} & \cellcolor{gray!10}\MMMetricCell{\textbf{2153.57}}{(\textcolor{myblue}{-83\%})} & \cellcolor{gray!10}\textbf{1.43} & \cellcolor{gray!10}\MMMetricCell{\textbf{50.00}}{(\textcolor{myyellow}{+16.67})} & \cellcolor{gray!10}\MMMetricCell{10647.53}{(\textcolor{myblue}{-51\%})} & \cellcolor{gray!10}\textbf{2.01} & \cellcolor{gray!10}\MMMetricCell{60.00}{(\textcolor{myyellow}{-3.33})} & \cellcolor{gray!10}\MMMetricCell{\textbf{291.50}}{(\textcolor{myblue}{-97\%})} & \cellcolor{gray!10}0.71 & \cellcolor{gray!10}\MMMetricCell{56.78}{(\textcolor{myyellow}{+0.78})} & \cellcolor{gray!10}\MMMetricCell{\textbf{5963.36}}{(\textcolor{myblue}{-64\%})} & \cellcolor{gray!10}\textbf{0.69} \\
\midrule
\multirow{4}{*}{\shortstack{\textbf{InternVL3.5}\\\textbf{4B}}} & Base & \textbf{73.33} & 6146.80 & \textbf{0.00} & \textbf{50.00} & 12331.67 & 0.00 & 60.00 & 15521.70 & 0.00 & \textbf{86.67} & 6032.93 & 0.00 & 67.11 & 11424.41 & 0.00 \\
 & TTA & \MMMetricCell{\textbf{73.33}}{(\textcolor{myyellow}{+0.00})} & \MMMetricCell{7233.90}{(\textcolor{myblue}{+18\%})} & -0.18 & \MMMetricCell{43.33}{(\textcolor{myyellow}{-6.67})} & \MMMetricCell{11446.67}{(\textcolor{myblue}{-7\%})} & -0.60 & \MMMetricCell{63.33}{(\textcolor{myyellow}{+3.33})} & \MMMetricCell{13226.83}{(\textcolor{myblue}{-15\%})} & 0.31 & \MMMetricCell{83.33}{(\textcolor{myyellow}{-3.34})} & \MMMetricCell{2895.00}{(\textcolor{myblue}{-52\%})} & 0.33 & \MMMetricCell{68.67}{(\textcolor{myyellow}{+1.56})} & \MMMetricCell{10090.25}{(\textcolor{myblue}{-12\%})} & 0.19 \\
 & DEER & \MMMetricCell{66.67}{(\textcolor{myyellow}{-6.66})} & \MMMetricCell{4338.30}{(\textcolor{myblue}{-29\%})} & -0.16 & \MMMetricCell{46.67}{(\textcolor{myyellow}{-3.33})} & \MMMetricCell{6498.03}{(\textcolor{myblue}{-47\%})} & 0.14 & \MMMetricCell{\textbf{73.33}}{(\textcolor{myyellow}{+13.33})} & \MMMetricCell{\textbf{10066.87}}{(\textcolor{myblue}{-35\%})} & \textbf{1.02} & \MMMetricCell{\textbf{86.67}}{(\textcolor{myyellow}{+0.00})} & \MMMetricCell{4273.20}{(\textcolor{myblue}{-29\%})} & 0.29 & \MMMetricCell{\textbf{68.78}}{(\textcolor{myyellow}{+1.67})} & \MMMetricCell{8587.95}{(\textcolor{myblue}{-25\%})} & 0.32 \\
 & \cellcolor{gray!10}\textbf{Ours} & \cellcolor{gray!10}\MMMetricCell{63.33}{(\textcolor{myyellow}{-10.00})} & \cellcolor{gray!10}\MMMetricCell{\textbf{2000.37}}{(\textcolor{myblue}{-67\%})} & \cellcolor{gray!10}-0.01 & \cellcolor{gray!10}\MMMetricCell{43.33}{(\textcolor{myyellow}{-6.67})} & \cellcolor{gray!10}\MMMetricCell{\textbf{1239.80}}{(\textcolor{myblue}{-90\%})} & \cellcolor{gray!10}\textbf{0.23} & \cellcolor{gray!10}\MMMetricCell{66.67}{(\textcolor{myyellow}{+6.67})} & \cellcolor{gray!10}\MMMetricCell{11226.97}{(\textcolor{myblue}{-28\%})} & \cellcolor{gray!10}0.61 & \cellcolor{gray!10}\MMMetricCell{83.33}{(\textcolor{myyellow}{-3.34})} & \cellcolor{gray!10}\MMMetricCell{\textbf{1129.63}}{(\textcolor{myblue}{-81\%})} & \cellcolor{gray!10}\textbf{0.62} & \cellcolor{gray!10}\MMMetricCell{65.56}{(\textcolor{myyellow}{-1.55})} & \cellcolor{gray!10}\MMMetricCell{\textbf{6092.91}}{(\textcolor{myblue}{-47\%})} & \cellcolor{gray!10}\textbf{0.35} \\
\midrule
\multirow{4}{*}{\shortstack{\textbf{InternVL3.5}\\\textbf{8B}}} & Base & \textbf{66.67} & 758.40 & 0.00 & 36.67 & 1873.20 & 0.00 & \textbf{70.00} & 11082.17 & 0.00 & 83.33 & 1669.20 & 0.00 & \textbf{70.11} & 4526.61 & 0.00 \\
 & TTA & \MMMetricCell{63.33}{(\textcolor{myyellow}{-3.34})} & \MMMetricCell{552.43}{(\textcolor{myblue}{-27\%})} & 0.02 & \MMMetricCell{30.00}{(\textcolor{myyellow}{-6.67})} & \MMMetricCell{705.83}{(\textcolor{myblue}{-62\%})} & -0.29 & \MMMetricCell{66.67}{(\textcolor{myyellow}{-3.33})} & \MMMetricCell{10307.00}{(\textcolor{myblue}{-7\%})} & -0.17 & \MMMetricCell{83.33}{(\textcolor{myyellow}{+0.00})} & \MMMetricCell{1578.00}{(\textcolor{myblue}{-5\%})} & 0.05 & \MMMetricCell{69.78}{(\textcolor{myyellow}{-0.33})} & \MMMetricCell{4217.21}{(\textcolor{myblue}{-7\%})} & 0.04 \\
 & DEER & \MMMetricCell{60.00}{(\textcolor{myyellow}{-6.67})} & \MMMetricCell{338.17}{(\textcolor{myblue}{-55\%})} & 0.05 & \MMMetricCell{33.33}{(\textcolor{myyellow}{-3.34})} & \MMMetricCell{\textbf{426.30}}{(\textcolor{myblue}{-77\%})} & 0.32 & \MMMetricCell{60.00}{(\textcolor{myyellow}{-10.00})} & \MMMetricCell{\textbf{4909.97}}{(\textcolor{myblue}{-56\%})} & -0.16 & \MMMetricCell{\textbf{86.67}}{(\textcolor{myyellow}{+3.34})} & \MMMetricCell{\textbf{376.90}}{(\textcolor{myblue}{-77\%})} & \textbf{0.89} & \MMMetricCell{64.89}{(\textcolor{myyellow}{-5.22})} & \MMMetricCell{\textbf{1861.21}}{(\textcolor{myblue}{-59\%})} & \textbf{0.22} \\
 & \cellcolor{gray!10}\textbf{Ours} & \cellcolor{gray!10}\MMMetricCell{\textbf{66.67}}{(\textcolor{myyellow}{+0.00})} & \cellcolor{gray!10}\MMMetricCell{\textbf{332.80}}{(\textcolor{myblue}{-56\%})} & \cellcolor{gray!10}\textbf{0.56} & \cellcolor{gray!10}\MMMetricCell{\textbf{50.00}}{(\textcolor{myyellow}{+13.33})} & \cellcolor{gray!10}\MMMetricCell{2457.33}{(\textcolor{myblue}{+31\%})} & \cellcolor{gray!10}\textbf{0.78} & \cellcolor{gray!10}\MMMetricCell{\textbf{70.00}}{(\textcolor{myyellow}{+0.00})} & \cellcolor{gray!10}\MMMetricCell{9639.83}{(\textcolor{myblue}{-13\%})} & \cellcolor{gray!10}\textbf{0.13} & \cellcolor{gray!10}\MMMetricCell{80.00}{(\textcolor{myyellow}{-3.33})} & \cellcolor{gray!10}\MMMetricCell{1318.53}{(\textcolor{myblue}{-21\%})} & \cellcolor{gray!10}0.01 & \cellcolor{gray!10}\MMMetricCell{69.67}{(\textcolor{myyellow}{-0.44})} & \cellcolor{gray!10}\MMMetricCell{3498.05}{(\textcolor{myblue}{-23\%})} & \cellcolor{gray!10}0.20 \\
\bottomrule[1.2pt]
\end{tabular}}
\typeout{MM-TABLE-NATURAL-WIDTH=\the\wd0; TARGET=\the\linewidth}
\typeout{MM-TABLE-NATURAL-HEIGHT=\the\ht0; effort=\the\dp0}
\makebox[\linewidth][c]{\ifdim\wd0>\linewidth\resizebox{\linewidth}{!}{\box0}\else\box0\fi}
\endgroup
\end{table*}

\subsection{Experimental Setup}
\paragraph{Datasets and Evaluation Metrics}
We evaluate on 8 benchmarks spanning textual and multimodal reasoning.
For textual reasoning, GSM8K~\cite{cobbe2021gsm8k} and MATH500~\cite{hendrycks2021math} assess general mathematical reasoning, while AMC 2023~\cite{aimo2024amc}, AIME 2024~\cite{aime2024}, and AIME 2025~\cite{aime2025} target competition-level reasoning. To further assess cross-domain generalization, we include GPQA Diamond~\cite{gpqa} and HumanEval~\cite{human_eval}, covering scientific reasoning and code generation, respectively.
For multimodal reasoning, we use the MMMU validation set~\cite{yue2024mmmu}, which covers multidisciplinary problems requiring joint visual-textual reasoning.
We report accuracy (Acc.) and average tokens per query (Tokens)
to jointly assess reasoning efficiency. We additionally report the Accuracy-Efficiency
Score (AES)~\cite{luo-etal-2026-o1}, which combines relative
accuracy changes and token savings using the default weighting
in O1-Pruner; higher values indicate a better accuracy--efficiency
trade-off.

\paragraph{Backbone Models and Baselines}
For textual reasoning, we evaluate DeepSeek-R1-Distill-Qwen~\cite{deepseekr1} (1.5B/7B/14B) and Qwen3~\cite{qwen3} (4B/8B/14B) against DEER~\cite{deer}, ThinkSwitcher~\cite{liang2025thinkswitcher}, CGRS~\cite{cgrs}, SAT~\cite{sat}, Mid-Think~\cite{midthink}, ASC~\cite{asc}, and CREST~\cite{crest}.
For multimodal reasoning, we evaluate Qwen3.5~\cite{qwen35} (2B/4B/9B) and InternVL3.5~\cite{internvl35} (2B/4B/8B) against native thinking, TTA~\cite{tta}, and DEER~\cite{deer}.
We additionally evaluate Qwen3-32B on GPQA Diamond and HumanEval.

\paragraph{Reinforcement Learning Settings}
We evaluate whether the reasoning-effort interface benefits RL through effort-diverse rollout sampling.
We use SmartThinker~\cite{hu2026smartthinker}, ATTNPO~\cite{nie2026attnpo} and GRPO~\cite{grpo} as efficient reasoning RL baselines on DeepSeek-R1-Distill-Qwen-1.5B.
For each baseline, we compare the original and augmented variants over the same RL steps.
Our method modifies only rollout collection through different reasoning-effort budgets, leaving the original optimization objective unchanged.

\paragraph{Implementation Details}
We adopt the officially recommended evaluation settings for each backbone when evaluating our method.
Textual inference-time baseline results are taken from their respective original papers, except for CREST~\cite{crest}, which we reproduce under our evaluation protocol. The multimodal and RL baselines are reproduced by us under the same evaluation settings as their corresponding comparisons.
Further implementation details and hyperparameter settings are provided in Appendix~A.

\paragraph{Baseline Comparability}
Results for prior test-time methods in
Table~\ref{tab:text_main_results} are taken from the
original papers, except for CREST~\cite{crest}, which we reproduce. 
For DEER~\cite{deer}, whose cited results use greedy decoding,
we additionally conduct matched-protocol evaluations across
six backbones and five benchmarks (Appendix~A.7).
We reproduce CREST under our protocol because its original settings differ in generation budget (32K vs. 16K tokens), evaluation metrics, and benchmark configurations.
We retain published ThinkSwitcher~\cite{liang2025thinkswitcher} results because the paper provides neither switcher checkpoints nor implementation code and leaves training details unspecified.

\subsection{Main Results}

\paragraph{Textual Reasoning}
Table~\ref{tab:text_main_results} summarizes the textual reasoning results.
With equal weighting across 30 model--benchmark pairs, our method achieves a mean relative token reduction of 32.9\% and a mean accuracy gain of 2.3 percentage points over Base.
Among test-time methods with benchmark results,
our method achieves the highest macro-averaged AES on all
backbones.
These results demonstrate a favorable accuracy--efficiency
trade-off across the evaluated model families and scales.

\providecolor{myyellow}{RGB}{184,80,40}
\providecolor{myblue}{RGB}{46,117,145}
\begin{table*}[!t]
\begingroup
\setlength{\abovecaptionskip}{4pt}
\caption{RL results on textual (150 training steps) and
multimodal (100 training steps) reasoning.
Changes are relative to the corresponding native-thinking
Base: \textcolor{myyellow}{accuracy (pp)} and
\textcolor{myblue}{tokens (\%)}.
Macro Avg averages over five textual benchmarks;
Overall reports results on the full MMMU validation set.
Bold indicates the best values within each backbone.}
\label{tab:rl_main_results}
\centering
\fontsize{7.5}{7.8}\selectfont
\setlength{\tabcolsep}{2.7pt}
\renewcommand{\arraystretch}{1.58}
\setlength{\aboverulesep}{1.2pt}
\setlength{\belowrulesep}{1.2pt}
\setlength{\lightrulewidth}{0.35pt}
\def\RLMetricCell#1#2{\raisebox{-2.5pt}{\shortstack[c]{#1\\[-1.6pt]{\fontsize{5.5}{5.7}\selectfont #2}}}}
\def\RLTriplet#1#2#3#4#5{\RLMetricCell{#1}{(\textcolor{myyellow}{#4})} & \RLMetricCell{#2}{(\textcolor{myblue}{#5})} & #3}
\setbox0=\hbox{\begin{tabular*}{\linewidth}{@{\extracolsep{\fill}}c|l|ccc|ccc|ccc|ccc|ccc|ccc}
\toprule[1.2pt]
\multicolumn{20}{c}{\textbf{(a) Textual Reasoning (150 RL Steps)}} \\[-2pt]
\midrule[0.9pt]
\multirow{2}{*}{\textbf{Model}} & \multirow{2}{*}{\textbf{Method}} & \multicolumn{3}{c|}{\textbf{GSM8K}} & \multicolumn{3}{c|}{\textbf{MATH500}} & \multicolumn{3}{c|}{\textbf{AIME 2024}} & \multicolumn{3}{c|}{\textbf{AIME 2025}} & \multicolumn{3}{c|}{\textbf{AMC 2023}} & \multicolumn{3}{c}{\textbf{Macro Avg}} \\[-2pt]
 &  & \textbf{Acc.}$\uparrow$ & \textbf{Tok.}$\downarrow$ & \textbf{AES}$\uparrow$ & \textbf{Acc.}$\uparrow$ & \textbf{Tok.}$\downarrow$ & \textbf{AES}$\uparrow$ & \textbf{Acc.}$\uparrow$ & \textbf{Tok.}$\downarrow$ & \textbf{AES}$\uparrow$ & \textbf{Acc.}$\uparrow$ & \textbf{Tok.}$\downarrow$ & \textbf{AES}$\uparrow$ & \textbf{Acc.}$\uparrow$ & \textbf{Tok.}$\downarrow$ & \textbf{AES}$\uparrow$ & \textbf{Acc.}$\uparrow$ & \textbf{Tok.}$\downarrow$ & \textbf{AES}$\uparrow$ \\[-2pt]
\midrule[0.9pt]
 & Base
 & 77.6 & 1193 & 0.00
 & 82.2 & 4723 & 0.00
 & 26.7 & 11941 & 0.00
 & 23.3 & 11879 & 0.00
 & 67.5 & 7729 & 0.00
 & 55.5 & 7493 & 0.00 \\
 & SmartThinker
 & \RLTriplet{77.7}{434}{0.64}{+0.1}{-64\%}
 & \RLTriplet{83.8}{2411}{0.55}{+1.6}{-49\%}
 & \RLTriplet{26.7}{7573}{0.37}{+0.0}{-37\%}
 & \RLTriplet{21.1}{7524}{-0.11}{-2.2}{-37\%}
 & \RLTriplet{\textbf{72.5}}{3622}{0.75}{+5.0}{-53\%}
 & \RLTriplet{56.4}{4313}{0.44}{+0.9}{-42\%} \\
\rowcolor{gray!10}
\cellcolor{white} & \textbf{\hspace{3pt}+ Ours}
 & \RLTriplet{77.9}{\textbf{429}}{0.65}{+0.3}{-64\%}
 & \RLTriplet{83.8}{\textbf{2129}}{0.61}{+1.6}{-55\%}
 & \RLTriplet{\textbf{30.0}}{7378}{\textbf{0.75}}{+3.3}{-38\%}
 & \RLTriplet{21.1}{6943}{-0.06}{-2.2}{-42\%}
 & \RLTriplet{71.7}{\textbf{3325}}{\textbf{0.76}}{+4.2}{-57\%}
 & \RLTriplet{56.9}{4041}{0.54}{+1.4}{-46\%} \\
 & ATTNPO
 & \RLTriplet{78.2}{431}{0.66}{+0.6}{-64\%}
 & \RLTriplet{\textbf{84.4}}{2300}{0.59}{+2.2}{-51\%}
 & \RLTriplet{25.6}{7273}{0.18}{-1.1}{-39\%}
 & \RLTriplet{20.0}{6911}{-0.29}{-3.3}{-42\%}
 & \RLTriplet{\textbf{72.5}}{3891}{0.72}{+5.0}{-50\%}
 & \RLTriplet{56.1}{4161}{0.37}{+0.7}{-44\%} \\
\rowcolor{gray!10}
\cellcolor{white} & \textbf{\hspace{3pt}+ Ours}
 & \RLTriplet{\textbf{78.9}}{430}{\textbf{0.69}}{+1.3}{-64\%}
 & \RLTriplet{84.2}{2131}{\textbf{0.62}}{+2.0}{-55\%}
 & \RLTriplet{28.9}{\textbf{7150}}{0.65}{+2.2}{-40\%}
 & \RLTriplet{21.1}{\textbf{6343}}{-0.01}{-2.2}{-47\%}
 & \RLTriplet{\textbf{72.5}}{3602}{\textbf{0.76}}{+5.0}{-53\%}
 & \RLTriplet{\textbf{57.1}}{\textbf{3931}}{0.54}{+1.7}{-48\%} \\
 & GRPO
 & \RLTriplet{77.1}{447}{0.59}{-0.5}{-63\%}
 & \RLTriplet{83.4}{2992}{0.41}{+1.2}{-37\%}
 & \RLTriplet{25.6}{8476}{0.08}{-1.1}{-29\%}
 & \RLTriplet{\textbf{25.6}}{7391}{0.67}{+2.3}{-38\%}
 & \RLTriplet{70.0}{4821}{0.49}{+2.5}{-38\%}
 & \RLTriplet{56.3}{4825}{0.45}{+0.9}{-36\%} \\
\rowcolor{gray!10}
\cellcolor{white}\multirow{-7}{*}{\shortstack{\textbf{DS-Qwen}\\\textbf{1.5B}}} & \textbf{\hspace{3pt}+ Ours}
 & \RLTriplet{77.6}{445}{0.63}{+0.0}{-63\%}
 & \RLTriplet{84.0}{2765}{0.48}{+1.8}{-41\%}
 & \RLTriplet{27.8}{8765}{0.39}{+1.1}{-27\%}
 & \RLTriplet{\textbf{25.6}}{6540}{\textbf{0.75}}{+2.3}{-45\%}
 & \RLTriplet{70.0}{4696}{0.50}{+2.5}{-39\%}
 & \RLTriplet{57.0}{4642}{\textbf{0.55}}{+1.5}{-38\%} \\
\bottomrule[1.2pt]
\end{tabular*}}
\typeout{RL-TEXT-WIDTH=\the\wd0; TARGET=\the\linewidth}
\makebox[\linewidth][c]{\ifdim\wd0>\linewidth\resizebox{\linewidth}{!}{\box0}\else\box0\fi}
\par\vspace{6pt}
\setbox0=\hbox{\begin{tabular*}{\linewidth}{@{\extracolsep{\fill}}c|l|ccc|ccc|ccc|ccc|ccc}
\toprule[1.2pt]
\multicolumn{17}{c}{\textbf{(b) Multimodal Reasoning (100 RL Steps)}} \\[-2pt]
\midrule[0.9pt]
\multirow{2}{*}{\textbf{Model}} & \multirow{2}{*}{\textbf{Method}} & \multicolumn{3}{c|}{\textbf{Sociology}} & \multicolumn{3}{c|}{\textbf{DLM}} & \multicolumn{3}{c|}{\textbf{EP}} & \multicolumn{3}{c|}{\textbf{Design}} & \multicolumn{3}{c}{\textbf{Overall}} \\[-2pt]
 &  & \textbf{Acc.}$\uparrow$ & \textbf{Tok.}$\downarrow$ & \textbf{AES}$\uparrow$ & \textbf{Acc.}$\uparrow$ & \textbf{Tok.}$\downarrow$ & \textbf{AES}$\uparrow$ & \textbf{Acc.}$\uparrow$ & \textbf{Tok.}$\downarrow$ & \textbf{AES}$\uparrow$ & \textbf{Acc.}$\uparrow$ & \textbf{Tok.}$\downarrow$ & \textbf{AES}$\uparrow$ & \textbf{Acc.}$\uparrow$ & \textbf{Tok.}$\downarrow$ & \textbf{AES}$\uparrow$ \\[-2pt]
\midrule[0.9pt]
 & Base
 & 43.33 & 2379 & 0.00
 & 30.00 & \textbf{5433} & 0.00
 & 50.00 & 21683 & 0.00
 & 60.00 & 2146 & 0.00
 & 58.78 & 9848 & 0.00 \\
 & GRPO
 & \RLTriplet{\textbf{60.00}}{3117}{\textbf{0.84}}{+16.67}{+31\%}
 & \RLTriplet{\textbf{50.00}}{5593}{\textbf{1.97}}{+20.00}{+3\%}
 & \RLTriplet{63.33}{\textbf{20459}}{0.86}{+13.33}{-6\%}
 & \RLTriplet{66.67}{\textbf{1544}}{\textbf{0.61}}{+6.67}{-28\%}
 & \RLTriplet{60.11}{9571}{0.10}{+1.33}{-3\%} \\
\rowcolor{gray!10}
\cellcolor{white}\multirow{-3}{*}{\shortstack{\textbf{Qwen3.5}\\\textbf{2B}}} & \textbf{\hspace{3pt}+ Ours}
 & \RLTriplet{53.33}{\textbf{2118}}{0.80}{+10.00}{-11\%}
 & \RLTriplet{40.00}{5945}{0.91}{+10.00}{+9\%}
 & \RLTriplet{\textbf{66.67}}{20682}{\textbf{1.05}}{+16.67}{-5\%}
 & \RLTriplet{\textbf{70.00}}{2738}{0.22}{+10.00}{+28\%}
 & \RLTriplet{\textbf{60.89}}{\textbf{9210}}{\textbf{0.17}}{+2.11}{-6\%} \\
\midrule
 & Base
 & 63.33 & 2848 & 0.00
 & 46.67 & 6483 & 0.00
 & 76.67 & 16578 & 0.00
 & \textbf{80.00} & 2824 & 0.00
 & 76.22 & 7806 & 0.00 \\
 & GRPO
 & \RLTriplet{66.67}{\textbf{2275}}{\textbf{0.36}}{+3.34}{-20\%}
 & \RLTriplet{53.33}{5844}{0.53}{+6.66}{-10\%}
 & \RLTriplet{\textbf{80.00}}{16302}{\textbf{0.15}}{+3.33}{-2\%}
 & \RLTriplet{\textbf{80.00}}{2129}{\textbf{0.25}}{+0.00}{-25\%}
 & \RLTriplet{\textbf{76.33}}{7569}{0.03}{+0.11}{-3\%} \\
\rowcolor{gray!10}
\cellcolor{white}\multirow{-3}{*}{\shortstack{\textbf{Qwen3.5}\\\textbf{4B}}} & \textbf{\hspace{3pt}+ Ours}
 & \RLTriplet{\textbf{70.00}}{2754}{0.35}{+6.67}{-3\%}
 & \RLTriplet{\textbf{63.33}}{\textbf{5364}}{\textbf{1.24}}{+16.66}{-17\%}
 & \RLTriplet{\textbf{80.00}}{\textbf{16293}}{\textbf{0.15}}{+3.33}{-2\%}
 & \RLTriplet{73.33}{\textbf{1841}}{-0.07}{-6.67}{-35\%}
 & \RLTriplet{\textbf{76.33}}{\textbf{7422}}{\textbf{0.05}}{+0.11}{-5\%} \\
\bottomrule[1.2pt]
\end{tabular*}}
\typeout{RL-MM-WIDTH=\the\wd0; TARGET=\the\linewidth}
\makebox[\linewidth][c]{\ifdim\wd0>\linewidth\resizebox{\linewidth}{!}{\box0}\else\box0\fi}
\endgroup
\end{table*}

\begin{figure*}[t]
    \centering
    \includegraphics[width=\textwidth]{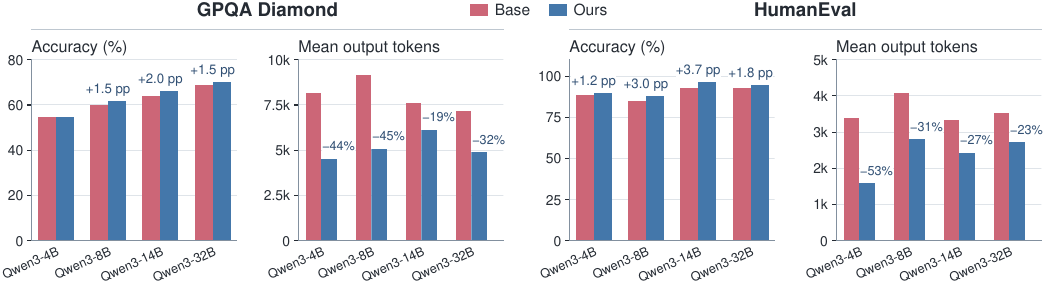}
    \vspace{-0.5cm}
    \caption{Accuracy and token usage on GPQA and HumanEval across different model scales.}
    \label{fig:cross_domain}
\end{figure*}

\paragraph{Multimodal Reasoning}
Table~\ref{tab:multimodal_main_results} presents training-free results on six backbones.
Our method reduces generation tokens by 35.4\% on average
relative to native thinking while improving Overall accuracy
by 0.4 percentage points.
Token reductions are observed on all six backbones and are
particularly substantial on InternVL3.5-2B and InternVL3.5-4B.
Discipline-level results further illustrate accuracy--efficiency trade-offs across multimodal tasks.

\paragraph{Integration with Reinforcement Learning}
Table~\ref{tab:rl_main_results} shows that effort-diverse
rollouts improve the accuracy--efficiency trade-off in
textual and multimodal RL.
On DS-Qwen-1.5B, our strategy achieves 5.0\% fewer generation tokens and 0.7 percentage points higher accuracy on average than the corresponding RL baselines.
Macro-averaged AES improves for all three textual baselines, as does Overall AES on both multimodal backbones.

\paragraph{Cross-Domain Generalization}
To evaluate generalization beyond the mathematical reasoning benchmarks used in the main experiments, we further evaluate Qwen3 models on GPQA Diamond and HumanEval, covering scientific and code reasoning, respectively.
As shown in Fig.~\ref{fig:cross_domain}, our method consistently improves the accuracy--efficiency trade-off across model scales.
On GPQA, it reduces generation tokens by 19--45\% while maintaining or improving accuracy; on HumanEval, it achieves 23--53\% token reduction together with 1.2--3.7 percentage-point accuracy gains.
These results demonstrate that the proposed reasoning-effort control generalizes beyond mathematical reasoning to distinct reasoning domains.

\subsection{Ablation Studies}
\label{sec:ablation}

\begin{figure*}[t]
    \centering
    \includegraphics[width=\textwidth]{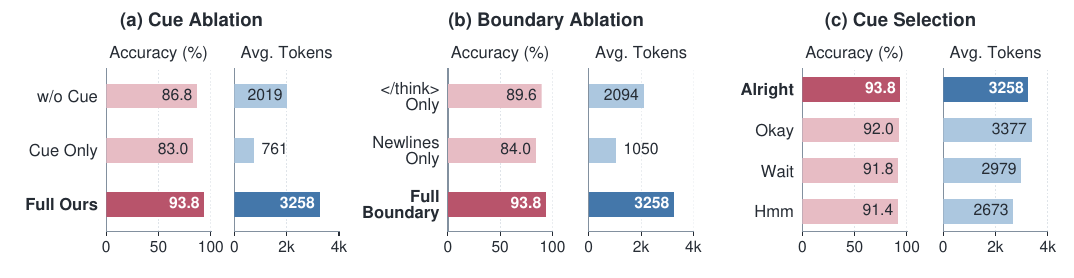}
    \caption{Ablation of the reasoning-effort interface on DeepSeek-R1-Distill-Qwen-7B over MATH500.
    \textbf{(a)} Effect of the continuation cue and boundary suppression.
    \textbf{(b)} Effect of different components of the reasoning boundary under the same suppression budget ($k=0.5$).
    \textbf{(c)} Comparison of different continuation cues with $k=0.5$.
    Detailed configurations are provided in  Table~\ref{tab:interface_ablation_setting}. Dark bars denote the full or default configuration.}
    \label{fig:interface_ablation}
\end{figure*}

\begin{table*}[t]
\centering
\caption{Detailed configurations for the reasoning-effort interface ablations on
DeepSeek-R1-Distill-Qwen-7B.
Only the component under study is changed within each ablation group.}
\label{tab:interface_ablation_setting}

\small
\setlength{\tabcolsep}{5pt}
\renewcommand{\arraystretch}{1.12}

\begin{tabularx}{\textwidth}{
@{}
>{\raggedright\arraybackslash}p{0.10\textwidth}
>{\raggedright\arraybackslash}p{0.13\textwidth}
>{\raggedright\arraybackslash}p{0.32\textwidth}
>{\raggedright\arraybackslash}p{0.24\textwidth}
>{\centering\arraybackslash}p{0.07\textwidth}
@{}
}
\toprule
\textbf{Group}
& \textbf{Variant}
& \textbf{Generation Prefix}
& \textbf{Suppressed Span}
& \textbf{$k$} \\
\midrule

Cue
& w/o Cue
& \texttt{<think>\textbackslash n\textbackslash n</think>\textbackslash n\textbackslash n}
& Full boundary:
  \texttt{</think>\textbackslash n\textbackslash n}
& 0.5
\\

& Cue Only
& \texttt{<think>\textbackslash n\textbackslash n</think>\textbackslash n\textbackslash n Alright}
& None
& 0
\\

& Full Ours
& \texttt{<think>\textbackslash n\textbackslash n</think>\textbackslash n\textbackslash n Alright}
& Full boundary:
  \texttt{</think>\textbackslash n\textbackslash n}
& 0.5
\\

\midrule

Boundary
& \texttt{</think>} Only
& \texttt{<think>\textbackslash n\textbackslash n</think>\textbackslash n\textbackslash n Alright}
& \texttt{</think>} only
& 0.5
\\

& Newlines Only
& \texttt{<think>\textbackslash n\textbackslash n</think>\textbackslash n\textbackslash n Alright}
& Trailing
  \texttt{\textbackslash n\textbackslash n} only
& 0.5
\\

& Full Boundary
& \texttt{<think>\textbackslash n\textbackslash n</think>\textbackslash n\textbackslash n Alright}
& Full boundary:
  \texttt{</think>\textbackslash n\textbackslash n}
& 0.5
\\

\midrule

Cue Selection
& \texttt{Alright}
& \texttt{<think>\textbackslash n\textbackslash n</think>\textbackslash n\textbackslash n Alright}
& Full boundary:
  \texttt{</think>\textbackslash n\textbackslash n}
& 0.5
\\

& \texttt{Okay}
& \texttt{<think>\textbackslash n\textbackslash n</think>\textbackslash n\textbackslash n Okay}
& Full boundary:
  \texttt{</think>\textbackslash n\textbackslash n}
& 0.5
\\

& \texttt{Wait}
& \texttt{<think>\textbackslash n\textbackslash n</think>\textbackslash n\textbackslash n Wait}
& Full boundary:
  \texttt{</think>\textbackslash n\textbackslash n}
& 0.5
\\

& \texttt{Hmm}
& \texttt{<think>\textbackslash n\textbackslash n</think>\textbackslash n\textbackslash n Hmm}
& Full boundary:
  \texttt{</think>\textbackslash n\textbackslash n}
& 0.5
\\

\bottomrule
\end{tabularx}
\end{table*}

The configurations of the ablation groups are summarized in
Table~\ref{tab:interface_ablation_setting}, with the corresponding results
reported in Fig.~\ref{fig:interface_ablation}.

\paragraph{Continuation Cue}
As shown in Fig.~\ref{fig:interface_ablation}(a), using the cue alone
($k=0$) yields 83.0\% accuracy with 761 tokens, while applying boundary
suppression without the cue increases the generation length to 2,019 tokens
and improves accuracy to 86.8\%.
Combining both components further raises accuracy to 93.8\% with 3,258 tokens.
These results indicate that the cue alone is insufficient to induce
substantial reasoning, whereas boundary suppression can partially restore
deeper reasoning; their combination provides the strongest continuation
behavior.

\paragraph{Reasoning-Boundary Composition}

To isolate the effect of boundary composition,
we fix the head set selected at $k=0.5$ using
the full boundary and vary only the masked positions.
Figure~\ref{fig:interface_ablation}(b) evaluates which part of the span is responsible for effort control.
Suppressing only \texttt{</think>} yields 89.6\% accuracy with 2,094 tokens, whereas suppressing only the trailing newlines
\texttt{\textbackslash n\textbackslash n} results in 84.0\% accuracy and 1,050 tokens.
Suppressing the boundary \texttt{</think>\textbackslash n\textbackslash n} produces the strongest effect, reaching 93.8\% accuracy and 3,258 tokens.
This result supports treating the full span, rather than either component alone, as the reasoning boundary.

\paragraph{Continuation Cue Ablation}
Figure~\ref{fig:interface_ablation}(c) further evaluates several lightweight continuation cues under the same suppression budget.
Among the tested cues, 
The preselected cue Alright achieves the highest
accuracy of 93.8\%, compared with 92.0\% for Okay,
91.8\% for Wait, and 91.4\% for Hmm.
Notably, Okay produces even longer responses than
Alright while achieving lower accuracy, suggesting
that the advantage of Alright is not simply due to
increased generation length.

\subsection{Adaptive Reasoning Behavior and Efficiency}
\label{sec:adaptive_efficiency_analysis}

\begin{figure*}[t]
    \centering
    \includegraphics[width=\textwidth]{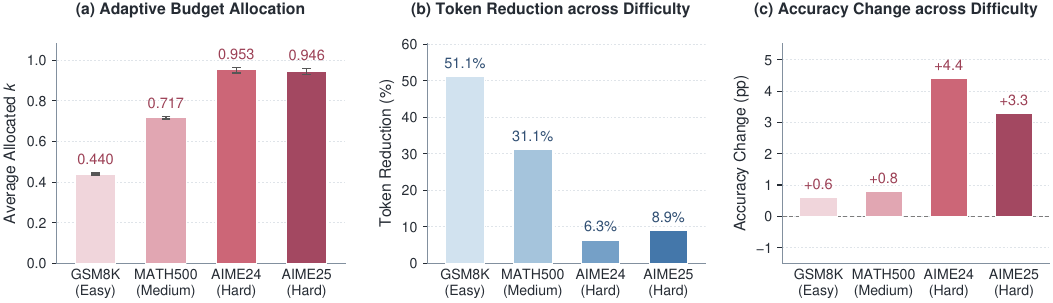}
    \caption{Difficulty-adaptive behavior of DeepSeek-R1-Distill-Qwen-14B across benchmarks spanning easy, medium, and hard reasoning difficulty.
    \textbf{(a)} Average suppression budget allocated by the dynamic controller, with 95\% confidence intervals.
    \textbf{(b)} Reduction in generation tokens achieved by our method relative to native thinking.
    \textbf{(c)} Accuracy change of our method relative to native thinking, measured in percentage points (pp).}
    \label{fig:difficulty_adaptive}
\end{figure*}

\paragraph{Difficulty-Conditioned Budget Allocation}
Figure~\ref{fig:difficulty_adaptive}(a) shows that the average allocated budget increases substantially with benchmark difficulty.
The controller assigns an average budget of $0.440$ on GSM8K and $0.717$ on MATH500, while allocating near-maximal budgets on AIME 24 and AIME 25 ($0.953$ and $0.946$, respectively).
The narrow confidence intervals indicate precise estimates of the mean allocated budgets.
Overall, the observed trend is consistent with allocating shallower reasoning to easier tasks while preserving greater reasoning effort for more demanding problems.

\paragraph{Difficulty-Dependent Efficiency Gains}
As shown in Fig.~\ref{fig:difficulty_adaptive}(b), the computational savings are strongly difficulty dependent.
Compared with native thinking, our method reduces generation tokens by $51.1\%$ on GSM8K and $31.1\%$ on MATH500, whereas the reductions are limited to $6.3\%$ and $8.9\%$ on AIME 24 and AIME 25.
Thus, most of the efficiency gain is obtained on lower-difficulty benchmarks, while more reasoning computation is retained on hard problems.

\paragraph{Accuracy under Adaptive Reasoning}
Figure~\ref{fig:difficulty_adaptive}(c) shows that this adaptive allocation does not trade efficiency for accuracy.
Relative to native thinking, accuracy improves by $0.6$ pp on GSM8K and $0.8$ pp on MATH500, and the gains increase to $4.4$ pp and $3.3$ pp on AIME 24 and AIME 25, respectively.
Together, these results suggest that the controller avoids uniformly compressing reasoning across tasks: it removes substantial computation where shorter reasoning is sufficient, while retaining deeper reasoning on harder benchmarks and maintaining or improving predictive performance.

\begin{figure*}[t]
    \centering
    \includegraphics[width=\textwidth]{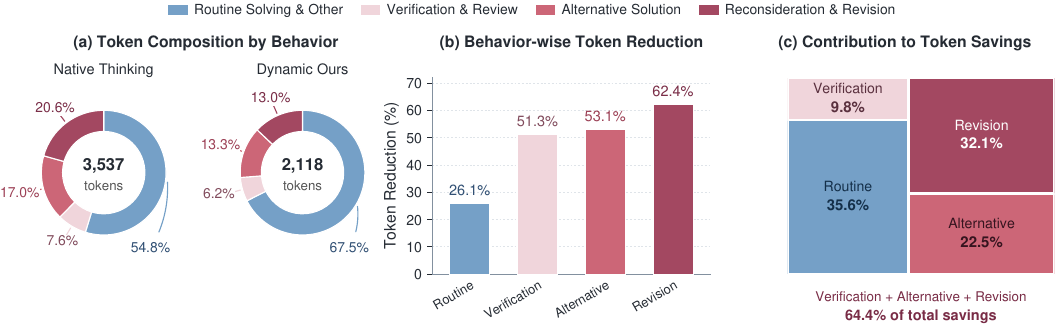}
    \caption{Behavioral decomposition of generation tokens on
    DeepSeek-R1-Distill-Qwen-7B over MATH500.
    Reasoning windows are categorized into routine solving, verification and review,
    alternative solution exploration, and reconsideration and revision.
    \textbf{(a)} Token composition under native thinking and our dynamic controller.
    \textbf{(b)} Behavior-wise token reduction,
    computed for category $c$ as
    $1-T_c^{\mathrm{ours}}/T_c^{\mathrm{think}}$,
    where $T_c$ denotes the average number of tokens assigned to that category.
    \textbf{(c)} Contribution of each category to the total token savings,
    computed as
    $(T_c^{\mathrm{think}}-T_c^{\mathrm{ours}})
    /\sum_j(T_j^{\mathrm{think}}-T_j^{\mathrm{ours}})$.}
    \label{fig:behavior_token_analysis}
\end{figure*}

\begin{figure*}[t]
    \centering
    \includegraphics[width=\textwidth]{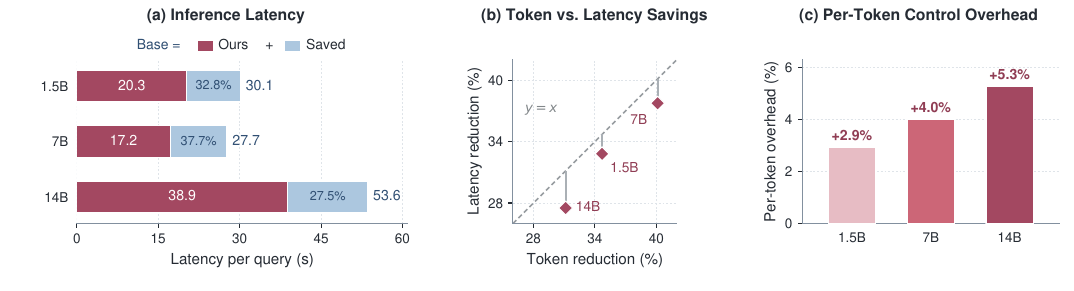}
    \caption{Inference-efficiency analysis on DeepSeek-R1-Distill-Qwen models over MATH500.
    \textbf{(a)} Average generation latency per query for native thinking (Base) and our dynamic controller.
    \textbf{(b)} Relationship between token reduction and generation-latency reduction; the dashed line denotes the ideal $y=x$ correspondence.
    \textbf{(c)} Additional per-token latency introduced by reasoning-effort control.}
    \label{fig:latency_analysis}
\end{figure*}

\begin{figure*}[t]
    \centering
    \includegraphics[width=\textwidth]{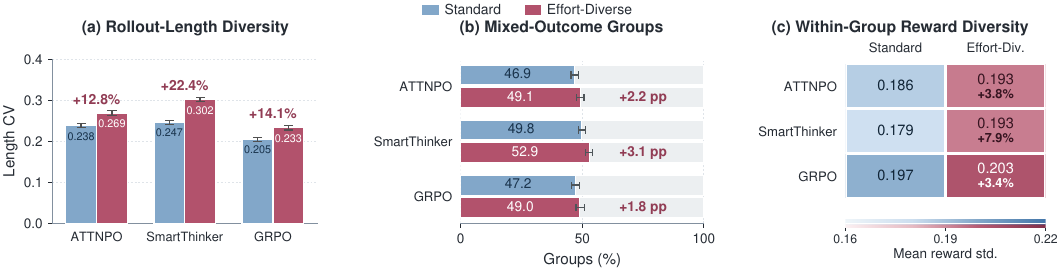}
    \caption{Rollout-diversity analysis on DeepSeek-R1-Distill-Qwen-1.5B.
    Standard sampling generates eight native-thinking rollouts per prompt; effort-diverse sampling mixes four native-thinking and four effort-controlled rollouts ($k=0.9$).
    \textbf{(a)} Rollout-length coefficient of variation, $\mathrm{CV}=\mathrm{Std}(L)/\mathrm{Mean}(L)$, measuring relative within-group length variation.
    \textbf{(b)} Fraction of mixed-outcome groups, defined as groups containing both correct and incorrect rollouts ($0<\#\mathrm{Correct}<8$); 
    \textbf{(c)} Mean within-group reward standard deviation, measuring reward contrast.
Error bars in (a) and (b) denote 95\% confidence intervals. Gains are computed from unrounded statistics.}
    \label{fig:rollout_diversity}
\end{figure*}

\paragraph{Behavior Taxonomy}
We perform a rule-based decomposition of newline-delimited reasoning windows
into four behavior categories.
\textit{Routine Solving \& Other} covers direct derivation, calculation, and
other forward reasoning steps that do not exhibit the reflective behaviors below.
\textit{Verification \& Review} denotes re-checking an existing derivation,
calculation, or conclusion without changing the current solution path.
\textit{Alternative Solution} captures exploration of a distinct solution
strategy without necessarily invalidating the preceding reasoning.
In contrast, \textit{Reconsideration \& Revision} requires an explicit rejection,
correction, or modification of previously generated reasoning.
The detailed classification rules and matching priorities are provided in
Appendix~A.6.

\paragraph{Behavioral Shift in Reasoning}
Figure~\ref{fig:behavior_token_analysis}(a) shows that our dynamic controller
reduces the average generation length from approximately 3,537 to 2,118 tokens
while substantially changing how the remaining tokens are distributed.
Routine solving remains the dominant component and increases from 54.8\% to
67.5\% of the generated trace, whereas verification, alternative exploration,
and revision all occupy smaller shares under dynamic control.
This shift suggests that the controller preserves a larger proportion of direct
solution construction while reducing auxiliary reflective reasoning.

\paragraph{Sources of Token Savings}
Figure~\ref{fig:behavior_token_analysis}(b) further shows that the reduction is
highly non-uniform across behaviors.
Routine solving is reduced by only 26.1\%, substantially less than verification
and review (51.3\%), alternative-solution exploration (53.1\%), and
reconsideration and revision (62.4\%).
As quantified in Fig.~\ref{fig:behavior_token_analysis}(c), these three
reflective behaviors jointly account for 64.4\% of the total token savings.
Therefore, the efficiency gain is driven primarily by pruning repeated checking,
secondary solution paths, and subsequent revisions, while comparatively
preserving the direct reasoning steps used to construct the solution.
This selective reduction provides a plausible explanation for why substantial
token savings can be achieved without degrading task accuracy.

\paragraph{Generation Latency}
As shown in Fig.~\ref{fig:latency_analysis}(a), the reduction in generated tokens translates into substantial wall-clock savings across model scales.
Our method reduces the average generation latency from 30.1\,s to 20.3\,s on DS-Qwen-1.5B, from 27.7\,s to 17.2\,s on DS-Qwen-7B, and from 53.6\,s to 38.9\,s on DS-Qwen-14B, corresponding to reductions of 32.8\%, 37.7\%, and 27.5\%, respectively.
This confirms that the token savings achieved by reasoning-effort control lead to practical inference acceleration.

\paragraph{Token Savings versus Latency Savings}
Figure~\ref{fig:latency_analysis}(b) shows a close correspondence between token reduction and latency reduction across all three model scales.
The latency reductions are slightly smaller than the corresponding token reductions, with all points lying below the $y=x$ reference.
This gap reflects the additional computation introduced by the control mechanism, but remains small relative to the savings obtained from shorter generations.

\paragraph{Control Overhead}
Figure~\ref{fig:latency_analysis}(c) directly quantifies this additional cost.
The per-token overhead is only 2.9\%, 4.0\%, and 5.3\% for the 1.5B, 7B, and 14B models, respectively.
Thus, although reasoning-effort control slightly increases the cost of each decoding step, this overhead is substantially outweighed by the reduction in generated tokens, yielding consistent net latency savings across model scales.

\subsection{Analysis of effort-Diverse Rollout Sampling}
\label{sec:rollout_diversity}

\paragraph{Trajectory Diversity}
Figure~\ref{fig:rollout_diversity}(a) shows that effort-diverse
sampling increases rollout-length CV by 12.8\% for ATTNPO,
22.4\% for SmartThinker, and 14.1\% for GRPO.
These consistent increases indicate greater relative
variation in reasoning length within rollout groups,
beyond that obtained through repeated native-thinking sampling.

\paragraph{Outcome Diversity}
As shown in Fig.~\ref{fig:rollout_diversity}(b), effort-diverse sampling increases the proportion of groups containing both correct and incorrect rollouts.
The improvement is particularly pronounced for ATTNPO and SmartThinker, with gains of 2.2 and 3.1 percentage points, respectively.
This suggests that the increased trajectory diversity also translates into more heterogeneous rollout outcomes, providing richer within-group correctness contrast for subsequent policy optimization.

\paragraph{Within-Group Reward Signal}
Figure~\ref{fig:rollout_diversity}(c) shows that the mixed-effort strategy generally increases within-group reward variation.
The mean reward standard deviation rises by 3.8\% for ATTNPO and 7.9\% for SmartThinker.
These results indicate that effort-diverse sampling increases within-group heterogeneity in trajectories and outcomes, yielding stronger reward differentiation for relative policy optimization.

\section{Conclusion}

In this work, we reveal native fine-grained reasoning controllability in existing models beyond their preset \textit{thinking}/\textit{non-thinking} modes.
By identifying the pre-inserted reasoning boundary as a key signal governing reasoning continuation, we develop a training-free interface for uncertainty-guided adaptive inference and effort-diverse RL rollout sampling. Extensive experiments across 13 model configurations, and 8 textual and multimodal reasoning benchmarks demonstrate strong generalization across model scales, modalities, and reasoning domains. 
Compared with native thinking, our method achieves mean relative token reductions of 32.9\% and 35.4\% in textual and multimodal reasoning, respectively, while improving average accuracy.
Our rollout strategy further improves textual RL accuracy by 0.7 percentage points on average over the competitive baselines while generating fewer tokens.

\bibliographystyle{IEEEtran}
\bibliography{references}



\section*{Supplementary material}

TABLE VI
MAIN INFERENCE CONFIGURATIONS USED IN OUR EXPERIMENTS. $T$ DENOTES TEMPERATURE, $p$ DENOTES TOP-$p$, WHILE “REP.” AND “PRES.” DENOTE REPETITION AND PRESENCE PENALTIES. “CUE” DENOTES THE MODEL-SPECIFIC CONTINUATION CUE USED BY OUR METHOD.

| Backbone | Precision | Sampling Configuration | Cue | Generation Limit |
| --- | --- | --- | --- | --- |
| DeepSeek-R1-Distill-Qwen | BF16 | $T$=0.6, $p$=0.95, Rep.=1.0 | `Alright` | 16,384 tokens |
| Qwen3 | BF16 | $T$=0.6, $p$=0.95, Rep.=1.0 | `Okay` | 16,384 tokens |
| Qwen3.5 | BF16 | $T$=1.0, $p$=0.95, top-$k$=20, Pres.=1.5, Rep.=1.0 | `The` | 32,768 tokens |
| InternVL3.5 | BF16 | $T$=0.6, $p$=0.95, top-$k$=50, Pres.=0, Rep.=1.0 | `Okay` | 32,768 tokens |

TABLE VII
HYPERPARAMETERS OF THE UNCERTAINTY-GUIDED DYNAMIC EFFORT CONTROLLER.

| Symbol | Value | Meaning |
| --- | --- | --- |
| $\tau$ | 0.1 | Threshold above which generation uncertainty activates stronger reasoning-effort intervention. |
| $\alpha$ | 1.0 | Maximum suppression budget that bounds the strongest allowable reasoning-effort intervention. |
| $\beta$ | 2.0 | Curvature parameter controlling how rapidly the suppression budget increases with uncertainty. |
| $k_{\mathrm{init}}$ | 0.1 | Initial suppression budget used before first-window uncertainty is available. |
| $\Delta^{+}_{\mathrm{init}}$ | 0.0 | Initial positive entropy increment used when no preceding reasoning window is available. |

# APPENDIX A
# IMPLEMENTATION AND REPRODUCIBILITY DETAILS

This section provides the implementation details required to reproduce the experiments reported in the main paper. Unless otherwise specified, the corresponding baseline and our method use identical generation and evaluation settings.

## *A.1 Model and Inference Configuration*

Table VI summarizes the generation settings and continuation cues used for each backbone family. All models are evaluated in BF16. For Qwen3.5 and InternVL3.5, the maximum context length is 40,960 tokens. For MMMU, each example contains at most eight images. Images are converted to RGB and inserted according to explicit placeholders when available; otherwise, their original order is preserved. No video input is used. The visual patch size of Qwen3.5 is 16. Input, visual, and output tokens are recorded separately, and the generation cost reported in the main paper refers only to generated output tokens. The hyperparameter configuration used for the uncertainty-guided dynamic effort controller is summarized in Table VII. The initial budget $k_{\mathrm{init}}$ is applied to the first reasoning window. Since no preceding window exists at initialization, we set $\Delta^{+}_{\mathrm{init}} = 0$. Subsequent suppression budgets are determined by the uncertainty-to-budget mapping defined in Sec. IV-A.

## *A.2 Prompt and Generation Templates*

*A.2.1 Reasoning Boundary and Continuation Cue:* Our method pre-inserts the following closed reasoning region into the input context before decoding:

```
<think>\n\n</think>\n\n
```

The fixed span </think>\n\n is treated as the reasoning boundary. The backbone-specific cue in Table VI is appended immediately after this boundary. Boundary suppression acts only on the fixed boundary positions and does not modify or truncate the generated sequence.

*A.2.2 Textual Reasoning:* For GSM8K, MATH500, AIME 2024, AIME 2025, AMC 2023, and GPQA Diamond, we use the following prompt:

```
Please reason step by step, and put your
final answer within \boxed{}.

Problem:
{question}
```

For HumanEval, we instead use the following code-generation prompt:

````
Please reason step by step, and put your
final Python code implementation within
```python and ``` markdown code blocks.

{question}
````

For all textual benchmarks, our method appends the corresponding continuation cue in Table VI after the pre-inserted reasoning boundary.

*A.2.3 Qwen3.5:* For MMMU multiple-choice questions, Qwen3.5 uses

```
Question: {question}

Options:
A. {option_a}
B. {option_b}
C. {option_c}
D. {option_d}

Please select the correct answer from the
options above.
At the end, output the final answer as:
Answer: <option letter>.
```

The native baseline uses the standard thinking mode, whereas our method starts from the pre-inserted reasoning boundary followed by the corresponding continuation cue.

*A.2.4 InternVL3.5:* The native-thinking baseline uses the following system instruction:

```
You are an AI assistant that rigorously
follows this response protocol:
1. First, provide a detailed analysis
enclosed in <think> and </think> tags.
2. After the thinking process, provide a
clear answer on a new line.
Ensure that the response is thorough but
focused and self-contained.
```
```

TABLE VIII
EVALUATION PROTOCOLS USED FOR THE REPORTED BENCHMARKS.

| Benchmark | #Examples | Metric | Evaluation |
|---|---|---|---|
| GSM8K | 1,319 | Avg@1 | Numerical-answer matching |
| MATH500 | 500 | Avg@1 | Answer extraction and mathematical-equivalence checking |
| AIME 2024 | 30 | Avg@3 | Integer-answer matching over three samples |
| AIME 2025 | 30 | Avg@3 | Integer-answer matching over three samples |
| AMC 2023 | 40 | Avg@3 | Integer-answer matching over three samples |
| MMMU | 900 | Avg@1 | Option matching or normalized open-ended answer matching |
| GPQA Diamond | 198 | Avg@1 | Option extraction with judge-based fallback |
| HumanEval | 164 | Pass@1 | Official execution-based evaluation |

TABLE IX
TRAINING CONFIGURATIONS USED IN OUR REINFORCEMENT-LEARNING EXPERIMENTS. "BATCH" DENOTES TRAIN/MINI/MICRO BATCH SIZES, WHERE THE MICRO-BATCH SIZE IS PER GPU. "P/R" DENOTES THE MAXIMUM PROMPT/RESPONSE LENGTHS. N AND C DENOTE NATIVE-THINKING AND EFFORT-CONTROLLED ROLLOUTS, RESPECTIVELY.

| Method | Backbone | Training Data | Batch | Rollout Composition | Max P/R | Sampling | LR | Steps |
|---|---|---|---|---|---|---|---|---|
| SmartThinker | DS-Qwen-1.5B | DeepScaleR-Preview | 64 / 16 / 8 | Base: 8N; Ours: 4N+4C ($k=0.9$) | 1500 / 8000 | $T=0.6$ | $1\times10^{-6}$ | 150 |
| ATTNPO | DS-Qwen-1.5B | DeepScaleR-Preview | 64 / 16 / 8 | Base: 8N; Ours: 4N+4C ($k=0.9$) | 1500 / 8000 | $T=0.6$ | $1\times10^{-6}$ | 150 |
| GRPO | DS-Qwen-1.5B | DeepScaleR-Preview | 64 / 16 / 8 | Base: 8N; Ours: 4N+4C ($k=0.9$) | 1500 / 8000 | $T=0.6$ | $1\times10^{-6}$ | 150 |
| GRPO | Qwen3.5-2B | MMMU test-derived | 16 / 8 / 1 | Base: 8N; Ours: 4N+4C ($k=0.9$) | 8192 / 16384 | $T=0.6$ | $1\times10^{-6}$ | 100 |
| GRPO | Qwen3.5-4B | MMMU test-derived | 16 / 8 / 1 | Base: 8N; Ours: 4N+4C ($k=0.9$) | 8192 / 16384 | $T=0.6$ | $1\times10^{-6}$ | 100 |

For our method, the assistant context is initialized with the pre-inserted reasoning boundary followed by the corresponding cue in Table VI. Images are inserted in their original order.

## *A.3 Evaluation Protocol*

Table VIII summarizes the benchmark sizes, metrics, and evaluation procedures. Generation length is measured by output tokens and excludes textual and visual input tokens.

*A.3.1 GSM8K and MATH500:* The evaluator extracts the final answer from `\boxed{}` or another recognized answer region. GSM8K uses normalized numerical matching, while MATH500 additionally applies mathematical-equivalence checking. Ambiguous cases may be reviewed by an auxiliary judge, with the automatic and reviewed decisions retained separately.

*A.3.2 AIME and AMC:* AIME 2024, AIME 2025, and AMC 2023 use integer reference answers. Three responses are sampled per problem for Avg@3, and each prediction is evaluated by matching the extracted final integer against the reference.

*A.3.3 MMMU:* MMMU is evaluated on its 900-example validation set using Avg@1. Answer extraction first considers the text after the final </think> marker and otherwise falls back to the end of the response.

For multiple-choice questions, the extracted option letter is matched directly against the reference. Open-ended answers are extracted from recognized answer regions and normalized before matching. Open-ended predictions additionally undergo a second review pass.

*A.3.4 GPQA Diamond:* GPQA Diamond contains 198 examples. The four answer options are shuffled using a fixed seed. Prediction extraction sequentially checks boxed answers, explicit final-answer patterns, and standalone option letters. A model-based judge is used only when deterministic extraction fails; failed judge calls are recorded as unresolved.

*A.3.5 HumanEval:* HumanEval contains 164 tasks and is evaluated with one completion per task. The extracted code is executed using the official `human_eval.execution.check_correctness` evaluator with the official tests and entry point. The execution timeout is 3 s per task.

*A.3.6 Randomness:* The default seed for Qwen3 textual evaluation, multimodal evaluation, and HumanEval is 3407. AIME and AMC use seeds 3407, 3408, and 3409 for the three samples used in Avg@3.

## *A.4 Boundary-Sensitive Head Calibration*

We first exclude all MATH500 examples from the MATH training split and then randomly sample 100 calibration questions with seed 3407. The prompts and generation settings follow those used for MATH500 evaluation, without boundary suppression. Attention statistics are computed in FP32. Following the boundary-response definition in Sec. III-A, we first average the valid decoding-step scores within each calibration example and then average the resulting example-level scores across the calibration set. Thus, each calibration example receives equal weight irrespective of its generation length.

TABLE X
RULE-BASED TAXONOMY USED FOR REASONING-BEHAVIOR ANALYSIS. THE LISTED TRIGGERS ARE REPRESENTATIVE RATHER THAN EXHAUSTIVE.

| Category | Definition | Representative Triggers |
| --- | --- | --- |
| **Reconsideration & Revision** | Corrects or rejects prior reasoning and changes the reasoning direction. | actually; wait; hold on; I made a mistake; I was wrong; reconsider; revise; rethink; scratch that; this is incorrect |
| **Alternative Solution** | Introduces a different strategy, branch, or perspective. | another approach; another way; alternatively; different method; alternative solution; instead; on the other hand; case 1/2 |
| **Verification & Review** | Checks or confirms existing reasoning without changing the solution path. | check; verify; confirm; validate; review; double-check; recalculate; sanity check; make sure; satisfy; match |
| **Routine Solving & Other** | Covers direct reasoning, calculation, explanation, and all remaining steps. | **Default category** |

### A.5 Reinforcement Learning Configuration

Table IX summarizes the configurations used in our reinforcement-learning experiments. For SmartThinker and ATTNPO, we follow their official implementations, including the original optimization objectives, reward functions, and method-specific hyperparameters. The baseline and our variant use identical training and sampling configurations; our method only changes the rollout composition from eight native-thinking trajectories to four native-thinking and four effort-controlled trajectories with a fixed suppression budget of $k = 0.9$. For Qwen3.5-2B, we construct the training set from the official MMMU test split because MMMU does not provide a dedicated training split for this setting. Compared with introducing an external training corpus, this split provides an official source that closely matches MMMUVal in task format, discipline coverage, and multimodal reasoning requirements. We use it exclusively as training data and never include it in the reported evaluation. To maintain strict separation from MMMUVal, we remove all overlapping examples beforehand, resulting in 1,846 multiple-choice questions across 30 disciplines. The resulting training set is kept in a fixed order without additional resampling.

### A.6 Behavior Classification Protocol

We apply a fixed rule-based taxonomy to categorize generated reasoning traces. Each trace is split into newline-delimited steps, with empty steps removed. Before matching, text is normalized using Unicode normalization, case folding, and whitespace collapsing. Each step receives a single category, and all tokens inherit that label. When a step matches multiple categories, the highest-priority label is assigned in the order Reconsideration & Revision $>$ Alternative Solution $>$ Verification & Review $>$ Routine Solving & Other. This ordering prioritizes explicit revision over alternative exploration, and alternative exploration over verification.

### A.7 Published and Reproduced DEER Results

To complement comparisons with published results, we re-evaluate DEER [20] on all six textual backbones and five mathematical benchmarks using our evaluation protocol. We use the same backbone checkpoints, task prompts, backbone decoding settings, and answer evaluation procedure as Base and Ours, while retaining DEER's method-specific probing and early-exit operations. GSM8K and MATH500 use Avg@1, and AIME 2024, AIME 2025, and AMC 2023 use Avg@3. Table XI contains four rows per backbone: our Base, DEER (orig.), DEER (repr.), and Ours. DEER (orig.) is taken from Table 13 of the final DEER paper, whose main experiments use greedy decoding with a single sample. Base, DEER (repr.), and Ours are evaluated under our protocol. All AES values are computed relative to the same-backbone Base shown in the table. Because the original DEER results retain their source protocol, their AES values are descriptive cross-protocol comparisons rather than controlled estimates of method effects. For DEER (repr.), total generated tokens include both output and auxiliary probe tokens; input tokens are excluded. Published token counts retain the source accounting. Macro Avg is the unweighted mean of the five benchmark metrics, including the five separately computed AES values. Under our matched protocol, our method achieves higher macro-averaged AES than reproduced DEER on all six backbones.

### A.8 Additional Fixed-Budget Sweeps

Figure 11 extends the fixed-budget analysis to two additional model sizes. On MATH500, the accuracy of DeepSeek-R1-Distill-Qwen-1.5B rises from 79.2% at $k = 0$ to 86.0% at $k = 0.4$, then stays within 85.2–86.6% for the remaining budgets. On MMMU, the mean output length of Qwen3.5-9B increases from 2,912 tokens at $k = 0.5$ to 8,787 at $k = 1.0$.

### A.9 Latency Measurement Protocol

We evaluate inference latency on MATH500 using DeepSeek-R1-Distill-Qwen (1.5B/7B/14B) on four NVIDIA L20 GPUs, each running an independent model replica with batch size 1. Both Base and Ours use PyTorch 2.8.0+cu128, Transformers 4.57.6, CUDA 12.8, and BF16 precision under identical measurement conditions. Timing includes prefill and decoding but excludes model loading, tokenization, input transfer, final text decoding, and disk I/O. CUDA synchronization is performed before and after each query, without explicit warm-up. We compute the effective per-token latency overhead as

$$\text{Overhead}_{\text{token}} = \left( \frac{\text{ms/token}_{\text{ours}}}{\text{ms/token}_{\text{base}}} - 1 \right) \times 100\%, \tag{17}$$

where ms/token includes both prefill and decoding, rather than isolating the controller's execution cost. The overhead is 2.9%, 4.0%, and 5.3% for the 1.5B, 7B, and 14B models, respectively.

TABLE XI
Published and reproduced DEER results. Base and Ours are our results from Table II. DEER (orig.) is taken from Table 13 of the original paper; DEER (repr.) is reproduced under our protocol, with output and probe tokens included. Published tokens retain the source accounting. All AES values use the same-backbone Base shown here, with $(\alpha, \beta, \gamma) = (1, 3, 5)$. Macro Avg averages the five benchmark metrics. Bold compares Base, DEER (repr.), and Ours. DEER (orig.) and its AES are cross-protocol references.

| **Model** | **Method** | **GSM8K** | | | **MATH500** | | | **AIME 2024** | | | **AIME 2025** | | | **AMC 2023** | | | **Macro Avg** | | |
|---|---|---|---|---|---|---|---|---|---|---|---|---|---|---|---|---|---|---|---|
| | | Acc.↑ | Tok.↓ | AES↑ | Acc.↑ | Tok.↓ | AES↑ | Acc.↑ | Tok.↓ | AES↑ | Acc.↑ | Tok.↓ | AES↑ | Acc.↑ | Tok.↓ | AES↑ | Acc.↑ | Tok.↓ | AES↑ |
| **DS-Qwen 1.5B** | Base | 77.6 | 1193 | 0.00 | 82.2 | 4723 | 0.00 | 26.7 | 11941 | 0.00 | **23.3** | 11879 | 0.00 | 67.5 | 7729 | 0.00 | 55.5 | 7493 | 0.00 |
| | DEER (orig.) | 74.7 | 984 | -0.01 | 67.8 | 2497 | -0.40 | 23.3 | 9557 | -0.44 | 10.0 | 9281 | -2.64 | 60.0 | 5496 | -0.27 | 47.2 | 5563 | -0.75 |
| | DEER (repr.) | 74.5 | **572** | 0.32 | 77.6 | **2644** | 0.16 | **32.2** | **8749** | **0.89** | 21.1 | **8626** | -0.20 | 68.3 | 5681 | 0.30 | 54.8 | **5255** | 0.30 |
| | **Ours** | **82.8** | 695 | **0.62** | **83.2** | 3084 | **0.38** | **32.2** | 10435 | 0.74 | **23.3** | 10378 | **0.13** | **76.7** | **4966** | **0.77** | **59.6** | 5912 | **0.53** |
| **DS-Qwen 7B** | Base | 89.9 | 532 | 0.00 | 92.8 | 3537 | 0.00 | 50.0 | 12662 | 0.00 | 30.0 | 11028 | 0.00 | **87.5** | 6366 | 0.00 | 70.0 | 6825 | 0.00 |
| | DEER (orig.) | 90.6 | 917 | -0.70 | 89.8 | 2143 | 0.23 | 49.2 | 9839 | 0.14 | 36.7 | 7257 | 1.01 | 85.0 | 4451 | 0.16 | 70.3 | 4921 | 0.17 |
| | DEER (repr.) | 84.4 | **482** | -0.21 | 83.2 | 2276 | -0.16 | **52.2** | 9086 | **0.42** | 33.3 | **10030** | 0.42 | **87.5** | 4728 | 0.26 | 68.1 | 5320 | 0.14 |
| | **Ours** | **90.5** | 511 | **0.06** | **93.0** | **2118** | **0.41** | 48.9 | **7342** | 0.31 | **43.3** | 10278 | **1.40** | 85.8 | **3319** | **0.38** | **72.3** | **4714** | **0.51** |
| **DS-Qwen 14B** | Base | 94.9 | 1122 | 0.00 | 94.4 | 3539 | 0.00 | 60.0 | 10343 | 0.00 | 36.7 | 11002 | 0.00 | 92.5 | 5333 | 0.00 | 75.7 | 6268 | 0.00 |
| | DEER (orig.) | 93.3 | 1040 | -0.01 | 89.8 | 2577 | 0.03 | 68.4 | 8115 | 0.64 | 36.7 | 10125 | 0.08 | 85.0 | 4240 | -0.20 | 74.6 | 5219 | 0.11 |
| | DEER (repr.) | 87.4 | **496** | 0.16 | 80.2 | 2587 | -0.48 | 63.3 | **8519** | **0.34** | **46.7** | **9632** | **0.94** | 88.3 | 4621 | -0.09 | 73.2 | **5171** | 0.17 |
| | **Ours** | **95.5** | 549 | **0.53** | **95.2** | **2437** | **0.34** | **64.4** | 9695 | 0.28 | 40.0 | 10020 | 0.36 | **93.3** | **4135** | **0.25** | **77.7** | 5367 | **0.35** |
| **Qwen3 4B** | Base | 95.1 | 2136 | 0.00 | 95.0 | 4823 | 0.00 | 60.0 | 12662 | 0.00 | 50.0 | 12720 | 0.00 | 92.5 | 7408 | 0.00 | 78.5 | 7950 | 0.00 |
| | DEER (orig.) | 94.5 | 1250 | 0.38 | 92.6 | 3214 | 0.21 | 63.3 | 9327 | 0.43 | 55.0 | 12039 | 0.35 | 87.5 | 4906 | 0.07 | 78.6 | 6147 | 0.29 |
| | DEER (repr.) | 94.3 | 1197 | 0.40 | 93.2 | 3633 | 0.15 | 64.4 | 10823 | 0.37 | 48.9 | 11831 | -0.04 | 93.3 | 6473 | 0.15 | 78.8 | 6791 | 0.21 |
| | **Ours** | **95.3** | **831** | **0.62** | **96.4** | **2796** | **0.46** | **66.7** | **9287** | **0.60** | **53.3** | **9831** | **0.43** | **95.8** | **5055** | **0.42** | **81.5** | **5560** | **0.51** |
| **Qwen3 8B** | Base | **95.8** | 2152 | 0.00 | 95.6 | 5166 | 0.00 | 66.7 | 12393 | 0.00 | 60.0 | 12835 | 0.00 | 90.0 | 7920 | 0.00 | 81.6 | 8093 | 0.00 |
| | DEER (orig.) | 95.2 | 1071 | 0.47 | 92.6 | 2732 | 0.31 | 61.7 | 8796 | -0.08 | 60.0 | 12229 | 0.05 | 92.5 | 4392 | 0.53 | 80.4 | 5844 | 0.26 |
| | DEER (repr.) | 95.5 | 1119 | 0.47 | 94.2 | 3230 | 0.30 | 60.0 | **10390** | -0.34 | **63.3** | 11844 | **0.24** | 87.5 | 6381 | 0.06 | 80.1 | 6593 | 0.15 |
| | **Ours** | 95.5 | **482** | **0.76** | **96.0** | **2699** | **0.49** | **70.0** | 10777 | **0.28** | 61.1 | **11414** | 0.17 | **93.3** | **4769** | **0.51** | **83.2** | **6028** | **0.44** |
| **Qwen3 14B** | Base | **95.7** | 1660 | 0.00 | 96.2 | 4598 | 0.00 | 73.3 | 11742 | 0.00 | 56.7 | 12820 | 0.00 | 92.5 | 6964 | 0.00 | 82.9 | 7557 | 0.00 |
| | DEER (orig.) | 95.3 | 840 | 0.47 | 94.0 | 3074 | 0.22 | 76.7 | 7619 | 0.49 | 66.7 | 11135 | 0.66 | 95.0 | 4763 | 0.40 | 85.5 | 5486 | 0.45 |
| | DEER (repr.) | 95.6 | 987 | 0.40 | 95.0 | 3046 | 0.28 | **75.6** | **9603** | **0.27** | **64.4** | 11281 | **0.53** | **94.2** | 5349 | 0.29 | **85.0** | 6053 | 0.35 |
| | **Ours** | **95.7** | **440** | **0.73** | **96.6** | **2086** | **0.56** | **75.6** | 10037 | 0.24 | 57.8 | **10352** | 0.25 | 93.3 | **3147** | **0.57** | 83.8 | **5212** | **0.47** |

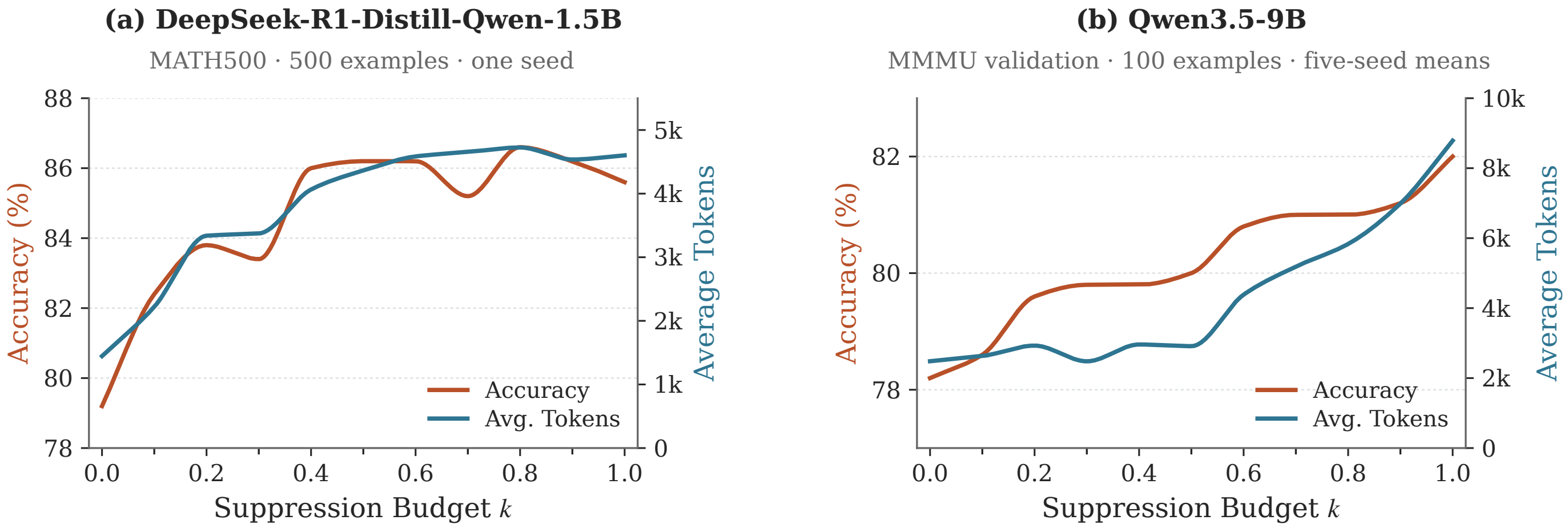


Fig. 11. Accuracy and mean output length under fixed suppression budgets. (a) DeepSeek-R1-Distill-Qwen-1.5B on all 500 MATH500 problems with one seed. (b) Qwen3.5-9B on the same 100 MMMU validation examples across five seeds.



\end{document}